\documentclass{article}
\usepackage{arxiv}
\usepackage{amsmath,amssymb}
\usepackage{graphicx}
\usepackage{xcolor}
\usepackage[numbers,sort&compress]{natbib}
\usepackage{float}
\usepackage[hidelinks]{hyperref}
\hypersetup{pdftitle={IZ-TSP100: An Offline Dataset for Traffic Signal Control with Bus Priority at 100 IntersectionZoo Intersections},pdfauthor={Philip-Roman Adam, Alexander Horn, Manas Gowda, Stefanie Schmidtner}}
\usepackage{authblk}

\usepackage[utf8]{inputenc}
\usepackage[T1]{fontenc}

\usepackage{booktabs}
\usepackage{array}
\usepackage{enumitem}
\usepackage{tikz}
\usepackage{pgfplots}
\usetikzlibrary{arrows.meta,positioning,calc,fit,backgrounds}
\usepgfplotslibrary{groupplots}
\setlist{nosep,leftmargin=*}

\newcolumntype{L}[1]{>{\raggedright\arraybackslash}p{#1}}

\pgfplotsset{compat=1.18}
\definecolor{dsBlue}{HTML}{4477AA}\definecolor{dsCyan}{HTML}{66CCEE}\definecolor{dsGreen}{HTML}{228833}
\definecolor{dsYellow}{HTML}{CCBB44}\definecolor{dsRed}{HTML}{EE6677}\definecolor{dsPurple}{HTML}{AA3377}
\definecolor{dsGrey}{HTML}{888888}
\colorlet{dsPGa}{dsCyan}\colorlet{dsPGb}{dsBlue}\colorlet{dsPGc}{dsPurple}
\colorlet{dsBinA}{dsBlue!14}\colorlet{dsBinB}{dsBlue!42}\colorlet{dsBinC}{dsBlue!75}\colorlet{dsBinD}{dsBlue!55!black}
\pgfplotsset{
  ds3/.style={font=\footnotesize, tick label style={font=\scriptsize}, label style={font=\footnotesize},
    title style={font=\footnotesize\bfseries, yshift=-1.5mm}, legend style={font=\scriptsize, draw=none, fill=none},
    axis lines=left, axis line style={black!60}, tick style={black!60}, grid=major, major grid style={black!10},
    every axis plot/.append style={line width=0.9pt}, legend cell align=left, error bars/error mark=none,
    tick align=outside, tickwidth=2pt},
}

\newcommand{\dsCohort}{9{,}339}
\newcommand{\dsCohortSixShare}{3.6}
\newcommand{\dsCrossings}{194}
\newcommand{\dsEpisodes}{58{,}000}
\newcommand{\dsFolds}{20 / 20 / 21 / 20 / 19}
\newcommand{\dsIZsites}{25{,}977}
\newcommand{\dsPGfivesix}{27}
\newcommand{\dsPGfour}{29}
\newcommand{\dsPGtwothree}{44}
\newcommand{\dsSites}{100}
\newcommand{\dsSteps}{104.4}
\newcommand{\dsVehRows}{6.26}
\newcommand{\dsVehMedK}{85}
\newcommand{\dvActOutside}{0}
\newcommand{\dvCacheDynOK}{180}
\newcommand{\dvCacheEpisodes}{875}
\newcommand{\dvCacheRLexact}{499 of 500}
\newcommand{\dvCarriedShare}{2.3}
\newcommand{\dvCensEndShare}{1.86}
\newcommand{\dvCensTeleShare}{0.041}
\newcommand{\dvClipped}{0}
\newcommand{\dvCompletedShare}{98.10}
\newcommand{\dvCrossM}{193.6}
\newcommand{\dvDiscardMean}{4.3}
\newcommand{\dvDiscardMed}{1.1}
\newcommand{\dvDiscardNinety}{11.4}
\newcommand{\dvDiscardedOnly}{4.2}
\newcommand{\dvDistinctMed}{25}
\newcommand{\dvDistinctSeq}{46{,}581}
\newcommand{\dvDistinctSetpoints}{6}
\newcommand{\dvDupVeh}{0}
\newcommand{\dvEnvEpisodes}{14{,}500}
\newcommand{\dvEpisodes}{58{,}000}
\newcommand{\dvFTcarHi}{494}
\newcommand{\dvFTcarLo}{7}
\newcommand{\dvFTcarMed}{119}
\newcommand{\dvHashDiffFour}{0}
\newcommand{\dvHashN}{277}
\newcommand{\dvMaskActionMasked}{0}
\newcommand{\dvMaskRLEpisodes}{293}
\newcommand{\dvMaskRLShare}{0.41}
\newcommand{\dvMaskRLSteps}{3{,}701}
\newcommand{\dvMaskRLWider}{3{,}701}
\newcommand{\dvNegDelay}{0}
\newcommand{\dvPairs}{2{,}000}
\newcommand{\dvPairsNetOK}{2{,}000}
\newcommand{\dvPairsRouteOK}{2{,}000}
\newcommand{\dvPendingOnly}{0.1}
\newcommand{\dvRLbusMed}{0.42}
\newcommand{\dvRLcarMed}{0.67}
\newcommand{\dvRepChildren}{600}
\newcommand{\dvRepEpisodes}{1{,}000}
\newcommand{\dvRepIdentical}{999}
\newcommand{\dvRepScenario}{2{,}000 of 2{,}000}
\newcommand{\dvRepSites}{100}
\newcommand{\dvRewardErr}{9e-16}
\newcommand{\dvRtCellsM}{508}
\newcommand{\dvRtDiff}{180}
\newcommand{\dvRtEpisodes}{1{,}000}
\newcommand{\dvSampleN}{277}
\newcommand{\dvShaFail}{0}
\newcommand{\dvShaFiles}{560{,}500}
\newcommand{\dvStepLenOK}{58{,}000}
\newcommand{\dvStepsAll}{104.4}
\newcommand{\dvSupFT}{42}
\newcommand{\dvSupTSP}{33}
\newcommand{\dvTeleNoneShare}{80}
\newcommand{\dvTelePerEp}{1.6}
\newcommand{\dvVehRowsB}{6.26}
\newcommand{\dvViewExcluded}{2{,}499}
\providecommand{\dnCollHalf}{0.003}
\providecommand{\dnCollNHalf}{35}
\providecommand{\dnCollNOne}{76{,}594}
\providecommand{\dnCollOne}{7.1}
\providecommand{\dnNeverHalf}{5.7}
\providecommand{\dnNeverOne}{2.0}
\providecommand{\dnNeverQuarter}{6.9}
\providecommand{\dnSeedMeanMedR}{20.3}
\providecommand{\dnSeedMeanMedT}{4.9}
\providecommand{\dnSeedRuns}{103{,}040}
\providecommand{\dnSeedSdMedR}{0.6}
\providecommand{\dnSeedSdMedT}{0.7}
\providecommand{\dnSeedSdQR}{2.2}
\providecommand{\dnSeedSdQT}{2.8}
\providecommand{\dnStepN}{277}
\providecommand{\dzAnyErrAll}{89}
\providecommand{\dzAnyErrCode}{45}
\providecommand{\dzCycleRelMed}{64}
\providecommand{\dzCycleRetMed}{71}
\providecommand{\dzDegenerate}{217}
\providecommand{\dzDemandDropC}{7}
\providecommand{\dzDemandShareT}{71}
\providecommand{\dzFailures}{0}
\providecommand{\dzGreenShiftMed}{10}
\providecommand{\dzGtHalfDAll}{0.7}
\providecommand{\dzGtHalfRAll}{16}
\providecommand{\dzGtHalfTAll}{0.4}
\providecommand{\dzGtTenDAll}{56}
\providecommand{\dzGtTenRAll}{61}
\providecommand{\dzGtTenTAll}{41}
\providecommand{\dzN}{25{,}977}
\providecommand{\dzNGtHalfRAll}{4{,}072}
\providecommand{\dzNeverMedCAll}{20.1}
\providecommand{\dzNeverMedCHi}{62}
\providecommand{\dzNeverMedDAll}{12.6}
\providecommand{\dzNeverMedRAll}{20.9}
\providecommand{\dzNeverMedRHi}{66}
\providecommand{\dzNeverMedTAll}{5.4}
\providecommand{\dzNoDemand}{217}
\providecommand{\dzNstat}{25{,}760}
\providecommand{\dzPooledRAll}{35}
\providecommand{\dzRetGreenLtTen}{30}
\providecommand{\dzRetimeBetter}{42}
\providecommand{\dzRetimeGainMed}{3.4}
\providecommand{\dzRetimeWorse}{17}
\providecommand{\dzRhoAll}{0.84}
\providecommand{\dzRuns}{103{,}908}
\providecommand{\dzScaledAll}{36}
\providecommand{\dzSignalsMed}{12}
\providecommand{\dzTurnTieAppr}{34}
\providecommand{\dzTurnTieSites}{57}
\providecommand{\dzXgtDesign}{36}
\providecommand{\dzXgtOne}{28}
\providecommand{\dcCapAll}{40}
\providecommand{\dcEitherAll}{50}
\providecommand{\dcFreeAll}{46}
\providecommand{\dcFreeMP}{24}
\providecommand{\dcFreeRL}{59}
\providecommand{\dcSwitchMP}{58}
\providecommand{\dcSwitchRL}{22}
\providecommand{\dmrEnforcedMax}{336}
\providecommand{\dmrFT}{113}
\providecommand{\dmrOrigEp}{1{,}411}
\providecommand{\dmrOrigEpShare}{71}
\providecommand{\dmrOrigMax}{7{,}282}
\providecommand{\dmrTSP}{200}
\providecommand{\dnbLinks}{0}
\providecommand{\dnbPrograms}{444}
\providecommand{\dnbSignals}{312{,}964}
\providecommand{\dnbTopShare}{59}
\providecommand{\dselRuleBTen}{7}
\providecommand{\dselRuleBTwenty}{10}
\providecommand{\duN}{474}
\providecommand{\duOneGtTen}{62}
\providecommand{\duOneMed}{19.7}
\providecommand{\duRMed}{49.3}
\providecommand{\duRho}{0.88}
\providecommand{\duTwoHigher}{86}
\providecommand{\duTwoMed}{59.8}
\newcommand{\drDecGB}{0.29}
\newcommand{\drDecCols}{19}
\newcommand{\drDecRowsM}{104.4}
\newcommand{\drDecBytesRow}{2.8}
\newcommand{\drVehGB}{24.75}
\newcommand{\drVehCols}{17}
\newcommand{\drVehRowsM}{6{,}257.6}
\newcommand{\drVehBytesRow}{4.0}
\newcommand{\drCroGB}{2.17}
\newcommand{\drCroCols}{10}
\newcommand{\drCroRowsM}{193.6}
\newcommand{\drCroBytesRow}{11.2}
\newcommand{\drTotalGB}{27.7}
\newcommand{\drFiles}{849}
\newcommand{\drOtherGB}{0.45}
\newcommand{\drEpisodes}{58{,}000}
\newcommand{\drCrossExc}{545}
\newcommand{\drViewValShare}{20.6}
\newcommand{\drArchiveGB}{281}
\newcommand{\drFactor}{10}
\newcommand{\dqRtEpisodes}{1{,}000}
\newcommand{\dqRtValuesM}{508}
\newcommand{\dqRtDiff}{180}
\newcommand{\dqRewardMaxDev}{$9\times10^{-10}$}
\newcommand{\dqViewEpisodes}{55{,}501}
\newcommand{\dqViewMaxDev}{$2\times10^{-7}$}
\newcommand{\dqScenPairs}{30}
\newcommand{\dqPolicyOK}{2{,}699{,}944}
\newcommand{\dqPolicyN}{2{,}700{,}000}
\newcommand{\dqLoadEpisode}{0.08}
\newcommand{\dqLoadSite}{45}
\newcommand{\usSites}{20}
\newcommand{\usDQNClassicalCar}{$+31$\,\%}
\newcommand{\usCQLRlCar}{$-45$\,\%}
\newcommand{\usCQLRlBus}{$-58$\,\%}
\newcommand{\usCQLClassicalCar}{$-24$\,\%}
\newcommand{\usRLCar}{$-48$\,\%}
\newcommand{\usRLBus}{$-60$\,\%}
\newcommand{\usDQNClassicalCarInt}{$-8$ to $+87$\,\%}
\newcommand{\usCQLClassicalCarInt}{$-44$ to $+1$\,\%}
\newcommand{\usMoBCBusLo}{$-29$\,\%}
\newcommand{\usMoBCBusHi}{$-42$\,\%}
\newcommand{\weSite}{New York City 3470}
\newcommand{\weRoute}{6611}
\newcommand{\weNeverFT}{11.8}
\newcommand{\weNeverMP}{9.8}
\newcommand{\weMoreCars}{157}
\newcommand{\weScheduled}{5{,}433}
\newcommand{\weCarried}{101}
\providecommand{\numSignalsMin}{5}
\providecommand{\numSignalsMed}{16}
\providecommand{\numSignalsMax}{32}
\providecommand{\numRecords}{25{,}760}
\providecommand{\numLedReleaseRemoved}{26}
\providecommand{\numLedReleaseRemovedLowPhase}{23}
\providecommand{\numLedHighPhaseScreened}{34}
\providecommand{\numLedHighPhaseAdded}{26}
\providecommand{\numLedRuleBDropped}{8}
\providecommand{\numLedRuleBDroppedNew}{5}
\newcommand{\ftiVsFTCar}{$-10.8$\,\% [$-16.0, -6.5$]}
\newcommand{\ftiVsFTBus}{$-9.0$\,\% [$-12.8, -5.6$]}
\newcommand{\ftiMaxPCar}{$-18.4$\,\% [$-24.0, -12.4$]}
\newcommand{\ftnMaxPCar}{$-27.2$\,\% [$-33.8, -20.5$]}
\newcommand{\ftiMaxPBus}{$-17.3$\,\% [$-23.3, -11.1$]}
\newcommand{\ftnMaxPBus}{$-24.8$\,\% [$-30.6, -18.6$]}
\newcommand{\ftiTeachCar}{$-36.4$\,\% [$-40.7, -31.7$]}
\newcommand{\ftnTeachCar}{$-43.3$\,\% [$-47.9, -38.6$]}
\newcommand{\ftiTeachBus}{$-58.7$\,\% [$-62.7, -54.2$]}
\newcommand{\ftnTeachBus}{$-62.4$\,\% [$-66.2, -58.2$]}
\newcommand{\pgRhoFT}{0.75}
\newcommand{\pgExplThree}{51}
\newcommand{\pgExplFive}{61}
\newcommand{\selPassFiveHi}{39}
\newcommand{\selPassFifteenHi}{74}

\newcommand{\dsname}{IZ-TSP100}
\newcommand{\datarepo}{Zenodo (\url{https://doi.org/10.5281/zenodo.25012857})}
\newcommand{\coderepo}{\url{https://github.com/urbanAIthi/iz-tsp100}}
\newcommand{\datalicence}{CC BY 4.0}
\newcommand{\codelicence}{AGPL-3.0-or-later}

\title{\dsname: An Offline Dataset for Traffic Signal Control with Bus Priority at 100 IntersectionZoo Intersections}

\author[1,*]{Philip-Roman Adam}
\author[1]{Alexander Horn}
\author[2]{Manas Gowda}
\author[1]{Stefanie Schmidtner}
\affil[1]{Technische Hochschule Ingolstadt, 85049 Ingolstadt, Germany}
\affil[2]{Arizona State University, Tempe, AZ, USA}
\affil[*]{Corresponding author: philip-roman.adam@thi.de}
\date{}
\renewcommand{\shorttitle}{\dsname: an offline dataset for traffic signal control with bus priority}

\begin{document}
\raggedbottom
\maketitle
\begin{abstract}
Learning traffic signal control from logged decisions often requires researchers to use the observations and rewards chosen during data collection. We introduce \dsname, an offline dataset that lets researchers reconstruct observations and rewards from vehicle records and study how bus priority affects other traffic. At 100 IntersectionZoo intersections with two to six signal phases, we evaluated 15 reinforcement learning policy configurations and 14 classical controller configurations on the same 20 demand realizations per intersection. The \dsEpisodes{} two-hour episodes contain \dsSteps~million decisions with feasible-action masks, \dsVehRows~billion vehicle observations within 250\,m of the stop line on incoming lanes, and \dsCrossings~million crossing records.

We also audited the IntersectionZoo demand generator across all \dsIZsites{} intersection scenarios in the release. We corrected four errors in how the generator assigns traffic counts to approaches, orders exits and identifies through movements. These changes determine which traffic movements a controller must serve. We also provide an optional capacity conditioning that reduces the demand where it exceeds what the signal can serve and re-times the signal for the reduced demand. Across the \dzNstat{} scenarios with demand, it lowers the median share of scheduled vehicles that never enter the network from \dzNeverMedCAll\,\% with the corrected generator to \dzNeverMedTAll\,\%, while \dzGtTenTAll\,\% of the scenarios still lose more than a tenth. We release simulation results for each scenario so researchers can select conditions suited to their experiments. In replay tests, \dvRepIdentical{} of \dvRepEpisodes{} episodes reproduced every archived table exactly. In the remaining episode, all 1{,}800 control actions matched.
\end{abstract}

\section{Introduction}
Learned traffic signal controllers are developed and tested in simulation~\cite{wei2019presslight,wei2019colight,chen2020thousand}, usually on a few networks, often regular grids of four-leg intersections~\cite{zhang2019cityflow,mei2024libsignal}. Benchmarks with real city layouts also hold only a handful of networks~\cite{ault2021resco}. Whether a controller works at intersections it was not trained on therefore remains mostly untested. IntersectionZoo (IZ)~\cite{jayawardana2025intersectionzoo} offers the layout diversity that is missing: signalized intersections across ten US cities, each with a road network, signal programs and traffic counts for the microscopic traffic simulator SUMO (Simulation of Urban Mobility)~\cite{lopez2018microscopic}. When we simulated all IZ intersections, we found that its demand generator schedules more traffic than the signals can serve, and that it contains errors in how it distributes the traffic over approaches and exits. We correct these errors and add an optional step that reduces the demand where it exceeds what the signal can serve. Together, these changes realize the potential of IZ for online traffic simulation at many intersections. On the corrected scenarios we then logged \dsEpisodes{} control episodes at 100 intersections. Each episode records every vehicle near the signal at every decision, together with the set of phases that the controller was allowed to choose. Offline methods can therefore learn from these logs with observations and rewards of the user's own choice, without running the simulator.

\textbf{IntersectionZoo and what we found.} Each IZ scenario is a small network cut from the city map around one signalized intersection. The intersection of interest lies at its centre. It is surrounded by its neighbouring intersections (a median of \dzSignalsMed{} further signals), whose fixed-time programs shape when and in which platoons vehicles arrive at the central one. We use all \dsIZsites{} scenarios in the IZ release at commit 912d102 (11 May 2025) and refer to each scenario as an intersection. Each scenario folder contains a road network and a traffic count file. IZ was built for eco-driving research, and its article reports experiments for individual cities. In an earlier study we extended IZ with an interface for signal control and with bus lines that follow a timetable~\cite{adam2026preference}. The present work builds on this extension.

We simulated all \dzN{} intersections with the released demand generator under their own fixed-time programs. Every run finished, but at most intersections a large part of the scheduled vehicles never entered the network, because the queue at the network boundary never clears. The statistics below cover the \dzNstat{} intersections with demand (Section~\ref{sec:scenarios}). A separate check of \duN{} sampled intersections finds a large loss under the settings of the released IZ code as well (Section~\ref{sec:scenval}). At the median intersection \dzNeverMedRAll\,\% of the vehicles scheduled in a two-hour window never enter. More than a tenth of the vehicles are lost at \dzGtTenRAll\,\% of the intersections and more than half at \dzNGtHalfRAll{} intersections (\dzGtHalfRAll\,\%). Among the intersections with five or six signal phases the median loss is \dzNeverMedRHi\,\%. The cause is the demand level. The IZ article assumes, as is common in eco-driving studies, that the traffic is below saturation~\cite{jayawardana2025intersectionzoo}. The generator, however, schedules more traffic than the signals can serve with IZ's driver model. At an intersection that loses a large part of its traffic, results measure how a controller copes with a permanent queue at the network boundary, not how well it controls the intersection.

A second, separate finding concerns how the generator distributes the traffic. It contains four errors. Three are implementation errors in how it assigns traffic counts to approaches and orders exits. The fourth lies in its turning rule, which can send most of the traffic of an approach into a right turn. We correct all four. At least one of them applies at \dzAnyErrAll\,\% of the intersections. The errors do not cause the lost traffic. They change which approaches and exits carry the traffic, so that the generated demand differs from the one that the count files describe. We did not repeat the experiments of the IZ article. Our findings concern the generated scenarios, not the conclusions of those experiments.

\textbf{Logged data.} Offline reinforcement learning (RL) learns a controller from logged decisions, without further interaction with a simulator. Offline RL benchmarks in other domains release logged transitions for one environment per task~\cite{fu2020d4rl,gulcehre2020rlunplugged,qin2022neorl}. None of them covers traffic signal control. Offline signal-control studies mostly build their data per study~\cite{zhang2023datalight,bokade2025offlight}, and the datasets that are openly available are small. The released part of DTRL, the dataset of DTLight~\cite{huang2023dtlight} (12 of the 16 datasets described there), covers 15 intersections in six SUMO scenarios with 100 one-hour episodes per behaviour policy, about 1.1 million transitions in 0.3\,GB. The released DataLight data~\cite{zhang2023datalight} hold about 100{,}000 transitions per data-quality level from two grid networks with 12 and 16 intersections (0.4\,GB). TransformerLight describes five datasets on the same two grids without stating their size, and the data folder linked from its repository requires access permission (checked November 2026)~\cite{wu2023transformerlight}.

A second limit weighs more than size. All of these datasets store, for each decision, one aggregated observation, the action and one scalar reward. Which observation a signal controller should receive is itself an open research question. Queue lengths, pressure, delays and combinations of them all have their advocates~\cite{wei2019presslight,zhang2022expression}. A dataset with one stored observation ties every learner to that design, and a dataset with one stored reward ties every learner to one objective. Without the set of feasible actions, a learner also cannot tell a deliberate choice from a forced one. Our records avoid all three limits. They store the state of every vehicle on an incoming lane near the signal at every decision, so that observations can be built from the logs (we validate one such reconstruction against the live simulator) and rewards can be defined afterwards. They also store the feasible-action mask, the set of phases that the controller was allowed to choose, with every decision. In total the records hold \dsSteps~million decisions and \dsVehRows~billion vehicle rows at 100 intersections (\drTotalGB\,GB in a compact columnar format).

The logged controllers followed different objectives. The classical controllers serve a fixed plan (fixed time), balance queues (max pressure) or add bus priority to either (rule-based priority, and max pressure with a bus term at ten setpoints). The RL policies minimize a weighted sum of bus delay and car delay at five bus weights, the trade-off of transit signal priority (TSP)~\cite{skabardonis1998control,christofa2013person}. The same records can thus train a controller for car delay alone, for bus priority at any weight or for another objective.

\textbf{Contributions.} This paper contributes two components.
\begin{enumerate}
\item \textbf{A corrected demand generator and simulation results for \dsIZsites{} intersections.} We correct four errors in how IZ assigns traffic counts to approaches, orders exits and identifies through movements. We also provide an optional \emph{capacity conditioning}, which reduces the demand where it exceeds what the controlled signal can serve and re-times the fixed-time program of that signal for the reduced demand. Without it, vehicles queue at the network boundary, a controller can lower its measured delay by keeping vehicles out, and training and evaluation measure that queue instead of the control of the intersection. Capacity conditioning makes the scenarios consistent with IZ's own assumption of traffic below saturation under its driver model. It is not a calibration to observed traffic by movement. Over the \dzNstat{} intersections with demand it lowers the median share of scheduled vehicles that never enter from \dzNeverMedCAll\,\% with the corrected generator to \dzNeverMedTAll\,\%, but it models the controlled signal only, and \dzGtTenTAll\,\% of the intersections still lose more than a tenth. We simulate all \dsIZsites{} intersections under four settings and release the results for each intersection, so that users can select scenarios for their experiments.
\item \textbf{\dsEpisodes{} logged control episodes at \dsSites{} intersections.} At 100 selected intersections with 2 to 6 signal phases, three independently trained RL policies per intersection, each evaluated at five bus weights (15 RL configurations), and 14 classical controller configurations each controlled the signal for 2\,h on 20 demand realizations. Every episode stores each decision (\dsSteps~million in total) with the feasible-action mask and the inputs for reconstructing the reward, a snapshot of every vehicle on an incoming lane within 250\,m at every decision (\dsVehRows~billion rows), and the crossing record of every vehicle (\dsCrossings~million records, including the crossings that were not completed).
\end{enumerate}

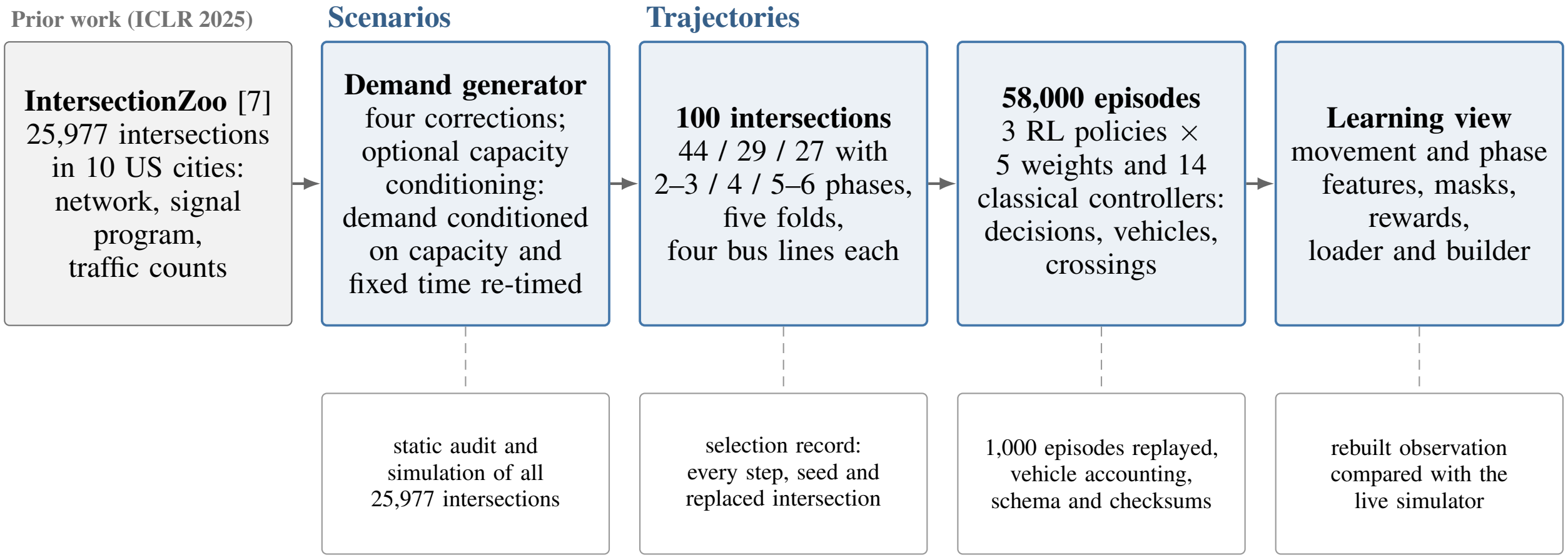
\begin{figure}[H]\centering
\begin{tikzpicture}[font=\footnotesize, node distance=7mm and 3mm,
  box/.style={draw=black!55, rounded corners=1.5pt, align=center, inner sep=2pt, minimum height=30mm, text width={(\linewidth-12mm)/5-4pt-0.7pt}, fill=black!5},
  rel/.style={box, fill=dsBlue!10, draw=dsBlue, line width=0.7pt},
  val/.style={draw=black!40, rounded corners=1.5pt, align=center, inner sep=2pt, text width={(\linewidth-12mm)/5-4pt-0.7pt}, minimum height=17mm, fill=white, font=\scriptsize},
  arr/.style={-{Latex[length=1.8mm]}, black!60, line width=0.8pt},
  part/.style={font=\footnotesize\bfseries, text=dsBlue!80!black, anchor=south west, inner sep=2pt, text height=1.6ex, text depth=0.45ex}]
\node[box] (iz) {\textbf{IntersectionZoo}~\cite{jayawardana2025intersectionzoo}\\ \dsIZsites{} intersections\\ in 10 US cities:\\ network, signal\\ program,\\ traffic counts};
\node[rel, right=of iz] (gen) {\textbf{Demand generator}\\ four corrections;\\ optional capacity conditioning:\\ demand conditioned\\ on capacity and\\ fixed time re-timed};
\node[rel, right=of gen] (sites) {\textbf{100 intersections}\\ \dsPGtwothree{} / \dsPGfour{} / \dsPGfivesix{} with\\ 2--3 / 4 / 5--6 phases,\\ five folds,\\ four bus lines each};
\node[rel, right=of sites] (traj) {\textbf{\dsEpisodes{} episodes}\\ 3 RL policies $\times$\\ 5 weights and 14\\ classical controllers:\\ decisions, vehicles,\\ crossings};
\node[rel, right=of traj] (views) {\textbf{Learning view}\\ movement and phase\\ features, masks,\\ rewards,\\ loader and builder};
\node[part, text=black!55, font=\scriptsize\bfseries] at (iz.north west |- gen.north) {Prior work (ICLR 2025)};
\node[part] at (gen.north west) {Scenarios};
\node[part] at (sites.north west |- gen.north) {Trajectories};
\draw[arr] (iz) -- (gen); \draw[arr] (gen) -- (sites); \draw[arr] (sites) -- (traj); \draw[arr] (traj) -- (views);
\node[val, below=of gen] (v1) {static audit and\\ simulation of all\\ \dzN{} intersections};
\node[val, below=of sites] (v2) {selection record:\\ every step, seed and\\ replaced intersection};
\node[val, below=of traj] (v3) {\dvRepEpisodes{} episodes replayed,\\ vehicle accounting,\\ schema and checksums};
\node[val, below=of views] (v4) {rebuilt observation\\ compared with the\\ live simulator};
\foreach \a/\b in {gen/v1, sites/v2, traj/v3, views/v4} \draw[black!40, densely dashed] (\a) -- (\b);
\end{tikzpicture}
\caption{\textbf{Overview of the resource.} Grey: IntersectionZoo, prior work by Jayawardana et al.~\cite{jayawardana2025intersectionzoo}, whose files we use unchanged. Blue: what this paper releases. The scenarios cover every IntersectionZoo intersection. The episodes were logged at 100 selected intersections with the corrected generator and capacity conditioning. Bottom row: the validation of each element.}
\label{fig:overview}\end{figure}

Fig.~\ref{fig:overview} shows how the two components build on each other, from left to right. The grey box is IZ, whose networks, signal programs and traffic counts we use unchanged. The blue boxes are what this paper releases: the corrected generator with capacity conditioning, which turns the IZ files into scenarios for every intersection, the selection of 100 intersections, the episodes logged at them, and the learning view, a set of ready-made observations, masks and rewards that the code of the release builds from the logs. The bottom row names the check that validates each element: the simulation of all intersections, the record of the selection, the replay of archived episodes and the comparison of the rebuilt observation with the simulator.

The two components serve two kinds of use.
\begin{enumerate}
\item[(i)] \emph{Simulation.} The corrected scenarios can be used for everything that IZ supports, optionally with the demand reduced to what the controlled signal can serve, and with the simulated loss of every intersection as a guide for choosing among them. This includes online RL for signal control, eco-driving, green-light speed advisory and other traffic research that needs many realistic intersections.
\item[(ii)] \emph{Learning from the logs.} The logged episodes support offline RL and offline RL followed by online training, multi-objective control and control with a preference that is set at run time, imitation of classical controllers, transfer to intersections that were not in the training data (the release fixes a split of the intersections into five folds), and studies of observation and reward design.
\end{enumerate}

The paper is organized as follows. Section~\ref{sec:construction} describes how the scenarios and the logs were generated, Section~\ref{sec:structure} how the files are organized, Section~\ref{sec:validation} the validation of both components, Section~\ref{sec:usage} the recommended use with an example, Section~\ref{sec:limitations} the limitations, and Section~\ref{sec:conclusion} concludes.

\section{Construction of the Dataset}\label{sec:construction}
The construction has two parts: the simulated scenarios, which exist for every IZ intersection, and the offline dataset, which contains the episodes that RL policies and classical controllers logged at 100 of these scenarios.

\subsection{Scenarios: demand for all IntersectionZoo intersections}\label{sec:scenarios}
\textbf{Source files.} Each IZ scenario consists of (i) a SUMO network file that defines the topology of the intersection of interest, whose signal a controller would operate (the \emph{controlled signal}), and of the intersections around it (a median of \dzSignalsMed{} further signals), together with the signal programs of all of them, and (ii) a file \texttt{inflows.txt} with one annual average daily traffic (AADT) value per lane for every leg~\cite{jayawardana2025intersectionzoo}. We use these files unchanged. This component covers all \dsIZsites{} intersection folders of the release.

\textbf{The released generator.} The IZ generator converts each AADT value to a peak-hour flow (factor 0.084), caps it at 900 vehicles per hour and lane, splits the flow of each approach over its exits by a turning rule (10\,\% right, 10\,\% left, the rest straight on), and inserts the vehicles of each lane as a Poisson process: the time gaps between successive vehicles are drawn from an exponential distribution whose mean is the inverse of the lane's flow, so that vehicles arrive at random at a constant mean rate.

We ask two separate questions. Does the generator assign traffic to the intended approaches and exits reproducibly? Given those movements, how much of the scheduled traffic can enter the network under a particular signal program? We address the first question by correcting the generator and the second by simulating each scenario with and without capacity conditioning.

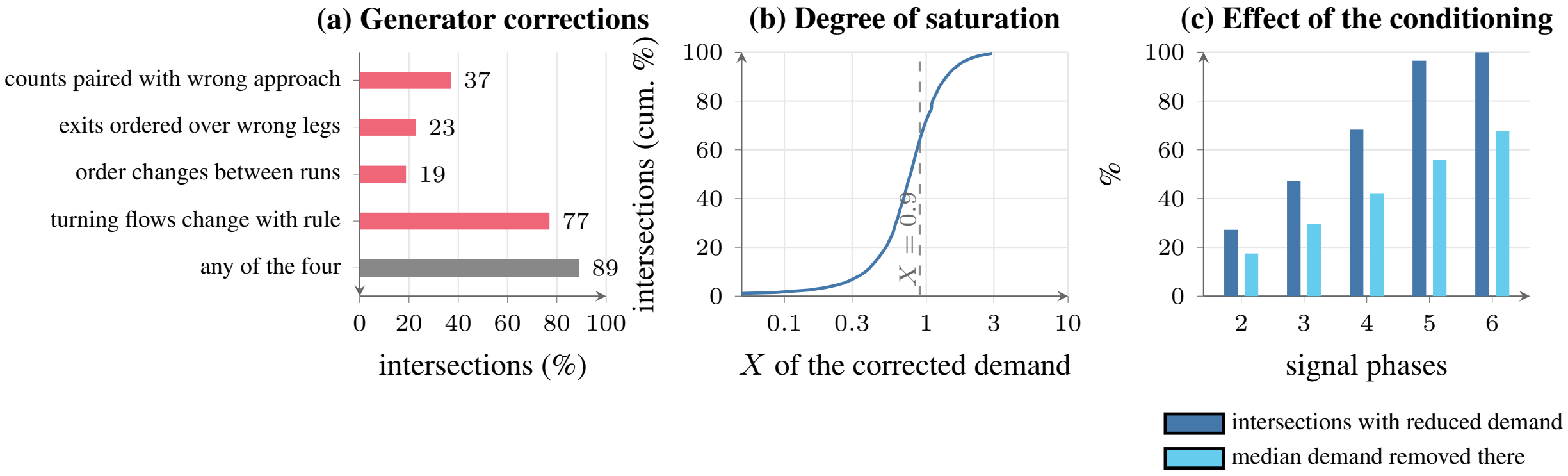
\begin{figure}[H]\centering\begin{tikzpicture}\begin{groupplot}[group style={group size=3 by 1, horizontal sep=14mm}, ds3, width=0.3\linewidth, height=4.1cm, scale only axis=false]\nextgroupplot[width=0.25\linewidth, title={(a) Generator corrections}, xbar, bar width=5pt, xmin=0, xmax=100, ytick={0,...,4}, yticklabels={{counts paired with wrong approach},{exits ordered over wrong legs},{order changes between runs},{turning flows change with rule},{any of the four}}, y dir=reverse, ymin=-0.6, ymax=4.6, ymajorgrids=false, xlabel={intersections (\%)}, nodes near coords, nodes near coords style={font=\scriptsize, anchor=west}, point meta=x, every node near coord/.append style={/pgf/number format/.cd, fixed, precision=0}]\addplot[draw=none, fill=dsRed, bar shift=0pt] coordinates {(37.0,0) (22.7,1) (18.8,2) (77.0,3)};\addplot[draw=none, fill=dsGrey, bar shift=0pt] coordinates {(89.0,4)};\nextgroupplot[title={(b) Degree of saturation}, xmode=log, xmin=0.05, xmax=10, ymin=0, ymax=100, log ticks with fixed point, xtick={0.1,0.3,1,3,10}, xlabel={$X$ of the corrected demand}, ylabel={intersections (cum.\ \%)}]\addplot[black!45, dashed, line width=0.6pt, forget plot] coordinates {(0.9,0) (0.9,100)};\addplot[dsBlue] coordinates {(0.02,0.5) (0.08669,1.5) (0.1491,2.5) (0.1951,3.5) (0.2331,4.5) (0.2672,5.5) (0.2917,6.5) (0.3164,7.5) (0.341,8.5) (0.3628,9.5) (0.3821,10.5) (0.3988,11.5) (0.4128,12.5) (0.4277,13.5) (0.4426,14.5) (0.4577,15.5) (0.4707,16.5) (0.4847,17.5) (0.4987,18.5) (0.5122,19.5) (0.525,20.5) (0.5381,21.5) (0.5462,22.5) (0.5564,23.5) (0.5681,24.5) (0.5786,25.5) (0.5867,26.5) (0.5938,27.5) (0.6,28.5) (0.6068,29.5) (0.616,30.5) (0.6255,31.5) (0.6332,32.5) (0.6404,33.5) (0.6465,34.5) (0.654,35.5) (0.6621,36.5) (0.6704,37.5) (0.6797,38.5) (0.6892,39.5) (0.6968,40.5) (0.705,41.5) (0.7116,42.5) (0.7181,43.5) (0.726,44.5) (0.734,45.5) (0.7416,46.5) (0.7506,47.5) (0.7604,48.5) (0.7695,49.5) (0.7797,50.5) (0.7874,51.5) (0.7957,52.5) (0.803,53.5) (0.8124,54.5) (0.8198,55.5) (0.8281,56.5) (0.8377,57.5) (0.8469,58.5) (0.8558,59.5) (0.8653,60.5) (0.8748,61.5) (0.8858,62.5) (0.8952,63.5) (0.9048,64.5) (0.916,65.5) (0.9278,66.5) (0.9395,67.5) (0.9521,68.5) (0.9641,69.5) (0.9773,70.5) (0.9905,71.5) (1.007,72.5) (1.024,73.5) (1.042,74.5) (1.06,75.5) (1.084,76.5) (1.091,77.5) (1.091,78.5) (1.101,79.5) (1.115,80.5) (1.143,81.5) (1.158,82.5) (1.187,83.5) (1.207,84.5) (1.232,85.5) (1.259,86.5) (1.295,87.5) (1.334,88.5) (1.369,89.5) (1.414,90.5) (1.462,91.5) (1.515,92.5) (1.584,93.5) (1.672,94.5) (1.754,95.5) (1.885,96.5) (2.063,97.5) (2.34,98.5) (2.917,99.5)};\node[font=\scriptsize, anchor=south west, text=black!60, rotate=90, inner sep=1pt] at (axis cs:0.9,2) {$X=0.9$};\nextgroupplot[title={(c) Effect of the conditioning}, ybar, bar width=4pt, ymin=0, ymax=100, xtick={2,...,6}, xlabel={signal phases}, ylabel={\%}, xmajorgrids=false, legend style={at={(0.5,-0.42)}, anchor=north, legend columns=1}, area legend, enlarge x limits=0.15]\addplot[draw=none, fill=dsBlue] coordinates {(2,27.18) (3,47.12) (4,68.25) (5,96.52) (6,100)};\addlegendentry{intersections with reduced demand}\addplot[draw=none, fill=dsCyan] coordinates {(2,17.5) (3,29.47) (4,41.96) (5,55.89) (6,67.58)};\addlegendentry{median demand removed there}\end{groupplot}\end{tikzpicture}
\caption{\textbf{Static audit of all \dsIZsites{} IntersectionZoo intersections.} (a) Intersections touched by each of the four errors: three implementation errors and the error in the turning rule. The fourth bar counts every intersection whose turning flows change with the corrected rule. The right-turn tie described in the text occurs at \dzTurnTieSites\,\% of the intersections. (b) Degree of saturation $X$ of the controlled signal for the corrected demand, before the conditioning factor is applied (cumulative share of intersections). The demand of the intersections to the right of the dashed line is reduced. (c) Share of intersections whose demand the conditioning reduces, by number of signal phases, and the median share of demand that is removed there.}
\label{fig:audit}\end{figure}

\textbf{Four errors.} We correct four errors in the generator. At least one of them applies at \dzAnyErrAll\,\% of the intersections (Fig.~\ref{fig:audit}a). The released behaviour remains available only to reproduce earlier results.
\begin{enumerate}
\item \emph{Counts paired with the wrong approaches.} \texttt{inflows.txt} lists every leg, but the generator paired its values with the incoming approaches only. After a leg that only leaves the intersection, every following approach received the count of its neighbour.
\item \emph{Exits ordered over the wrong number of legs.} The turning rule orders the exits of an approach from right to left. The released code computed this order modulo the number of incoming approaches instead of the number of legs, which assigns the turning shares to the wrong exits.
\item \emph{Undefined order of exits.} Where error~2 gives two exits the same position, the released code took them in the iteration order of a Python set. Python does not specify this order. For strings it changes with the hash seed of each interpreter start, and it can also differ between Python versions. The same intersection and seed could therefore yield different demand (routes changed at 12 of 130 tested intersections). We fixed this: correcting error~2 removes the ties, and where the released behaviour is reproduced, ties follow the alphabetical order of the exits.
\item \emph{Right turns treated as the through movement.} For an approach with two exits, the released rule takes the exit reached by more lanes as the through movement. On a tie it sends 90\,\% of the traffic to the exit on the right, even where that exit is a right turn (\dzTurnTieAppr\,\% of all approaches, at \dzTurnTieSites\,\% of the intersections). It also sends 90\,\% into one turn at approaches with two turns and no through exit. The corrected rule identifies the through exit from the geometry and keeps the shares of 10\,\% per turn, which remain IZ's assumption because no turning counts exist to check them. An approach without a through exit splits its traffic by lane connections.
\end{enumerate}
Errors 1 to 3 are errors of the implementation: the code does not do what its own rule states (at least one of them applies at \dzAnyErrCode\,\% of all intersections). Error 4 lies in the rule itself: the code implements it as written, but the rule takes a right turn for the through movement. An intersection is counted when the condition of an error is present in its files. The release lists every intersection with the errors that apply (\texttt{scenarios/audit/generator\_errors.csv}), every approach with its turning shares under both rules (\texttt{turns\_all.csv.gz}) and the capacity values of the next paragraphs (\texttt{static\_all.csv}).

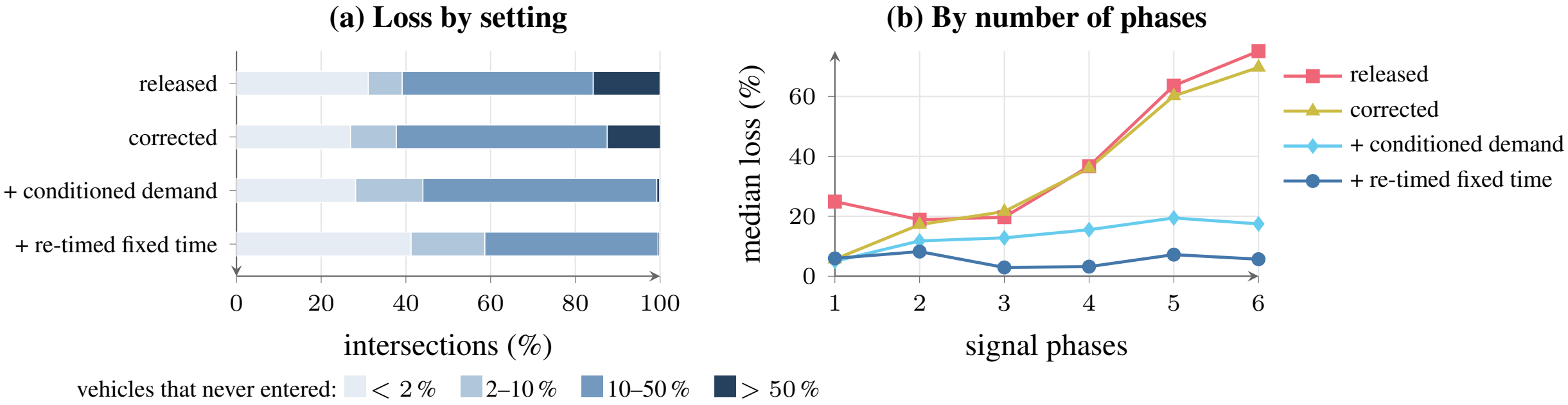
\begin{figure}[H]\centering\begin{tikzpicture}\begin{groupplot}[group style={group name=gl, group size=2 by 1, horizontal sep=6mm}, ds3, width=0.36\linewidth, height=3.9cm]\nextgroupplot[title={(a) Loss by setting}, xbar stacked, bar width=7pt, xmin=0, xmax=100, ytick={0,1,2,3}, yticklabels={{released},{corrected},{+ conditioned demand},{+ re-timed fixed time}}, y dir=reverse, ymin=-0.6, ymax=3.6, ymajorgrids=false, xlabel={intersections (\%)}]\addplot[draw=white, line width=0.3pt, fill=dsBinA] coordinates {(31.1,0) (26.9,1) (28.1,2) (41.2,3)};\addplot[draw=white, line width=0.3pt, fill=dsBinB] coordinates {(8.0,0) (10.8,1) (15.9,2) (17.4,3)};\addplot[draw=white, line width=0.3pt, fill=dsBinC] coordinates {(45.1,0) (49.8,1) (55.2,2) (40.9,3)};\addplot[draw=white, line width=0.3pt, fill=dsBinD] coordinates {(15.8,0) (12.6,1) (0.7,2) (0.4,3)};\nextgroupplot[title={(b) By number of phases}, xshift=12mm, xtick={1,...,6}, ymin=0, xlabel={signal phases}, ylabel={median loss (\%)}, legend style={at={(1.03,1)}, anchor=north west}]\addplot[dsRed, mark=square*, mark size=1.6pt] coordinates {(1,24.91) (2,18.83) (3,19.7) (4,36.68) (5,63.6) (6,75.12)};\addlegendentry{released}\addplot[dsYellow, mark=triangle*, mark size=1.6pt] coordinates {(1,5.673) (2,17.22) (3,21.59) (4,36.05) (5,60.16) (6,69.7)};\addlegendentry{corrected}\addplot[dsCyan, mark=diamond*, mark size=1.6pt] coordinates {(1,4.995) (2,11.78) (3,12.8) (4,15.51) (5,19.45) (6,17.46)};\addlegendentry{+ conditioned demand}\addplot[dsBlue, mark=*, mark size=1.6pt] coordinates {(1,5.949) (2,8.214) (3,2.921) (4,3.188) (5,7.197) (6,5.671)};\addlegendentry{+ re-timed fixed time}\end{groupplot}\node[anchor=north, font=\scriptsize] at ([yshift=-9mm]$(gl c1r1.south west)!0.5!(gl c1r1.south east)$) {vehicles that never entered: \tikz\fill[dsBinA] (0,0) rectangle (2.2mm,2.2mm);\,$<2$\,\%\quad \tikz\fill[dsBinB] (0,0) rectangle (2.2mm,2.2mm);\,2--10\,\%\quad \tikz\fill[dsBinC] (0,0) rectangle (2.2mm,2.2mm);\,10--50\,\%\quad \tikz\fill[dsBinD] (0,0) rectangle (2.2mm,2.2mm);\,$>50$\,\%\quad};\end{tikzpicture}
\caption{\textbf{Simulated loss of scheduled demand under the four generator settings} (fixed-time control, 2\,h after 1\,h run-up, one demand seed, 0.5\,s step, \dzNstat{} intersections with demand). (a) Share of intersections by the share of scheduled vehicles that never entered the network. (b) Median loss by number of signal phases.}
\label{fig:loss}\end{figure}

\textbf{Simulation of all intersections.} To measure what the generator produces, we simulated every one of the \dzN{} IZ intersections under four settings, each of which includes the previous one: (i) the released generator, (ii) the corrected generator, (iii) the corrected generator with demand that is conditioned on the capacity of the signal, and (iv) the same with a re-timed fixed-time program. Settings (iii) and (iv) are the two steps of the capacity conditioning that is described below. Each run uses the fixed-time programs of the intersection and its neighbours, a 1\,h run-up, in which the network fills, and a 2\,h window in which we measure, one demand seed (two further seeds for the first and the last setting, Section~\ref{sec:scenval}), and plain SUMO with the settings of the dataset (0.5\,s step, insertion and teleport limits, four bus lines, see \emph{Simulation} in Section~\ref{sec:trajectories}). For every vehicle scheduled in the window we recorded whether it entered the network, completed its trip or was still in the network at the end. We call the share of scheduled vehicles that never entered the \emph{loss}. All \dzRuns{} runs finished (\dzFailures{} failures). \dzNoDemand{} intersections schedule fewer than 100 vehicles in the window under the corrected generator, because their AADT values are close to zero. They are simulated but left out of the statistics below, which cover \dzNstat{} intersections. Table~\ref{tab:generator} lists the four settings with their scheduled demand and their loss, and Fig.~\ref{fig:loss} shows the distribution of the loss over the intersections.

\textbf{Released and corrected demand.} Under the released generator the median intersection cannot admit \dzNeverMedRAll\,\% of its scheduled vehicles, \dzGtTenRAll\,\% of the intersections lose more than 10\,\% and \dzGtHalfRAll\,\% (\dzNGtHalfRAll{} intersections) more than half (first row of Table~\ref{tab:generator}, Fig.~\ref{fig:loss}a). Over all intersections \dzPooledRAll\,\% of the scheduled vehicles never enter. The four corrections change which approaches and exits carry the traffic and lower the scheduled demand by \dzDemandDropC\,\%, but the loss stays at a median of \dzNeverMedCAll\,\%. A vehicle can enter the network successfully even when the generator assigns it to the wrong approach or exit. The share of vehicles that never enter therefore cannot establish whether the generator assigns traffic correctly. The excess demand, not the errors, causes the loss: the degree of saturation of an intersection, defined below, predicts its simulated loss (Spearman rank correlation \dzRhoAll{} across the \dzNstat{} intersections with demand, for the corrected demand). The corrections matter for a different reason: they decide which movements a controller has to serve.

\textbf{Capacity conditioning.} Lost demand causes two problems. First, a controller whose queues spill back to the network boundary keeps further vehicles out of the network, and these vehicles add nothing to the measured delay or to a delay-based reward. A controller can thus improve its score by blocking the entry. Second, such scenarios contradict IZ's own modelling assumption that ``vehicle flow is not at saturation''~\cite{jayawardana2025intersectionzoo}. We therefore offer the option to run IZ with \emph{capacity conditioning}, which brings the demand of an intersection to what its signal can serve. It is optional, since some users need oversaturated scenarios. It consists of two steps that belong together: the demand is conditioned on the capacity of the controlled signal, and the fixed-time program of that signal is re-timed for the new demand, because the released program was set for other traffic. We provide both for every IZ intersection.

\emph{Step 1: conditioned demand.} How much a signal can serve depends on the driver model. The cap of 900\,veh/h per lane equals a lane's capacity at 50\,\% green only for a saturation flow of 1{,}800\,veh/h, which SUMO's default driver model reaches (1{,}804\,veh/h in our measurement). The saturation flow is the rate at which a standing queue discharges during green. IZ's drivers accelerate slowly (0.74\,m/s$^2$ on average) and discharge only 1{,}338\,veh/h of green per lane (measured as the discharge rate of a standing queue on one lane in SUMO~1.25), and programs with three to six phases give a movement 13 to 27\,\% of the cycle. For each intersection we compute the degree of saturation $X$ of the controlled signal, a critical volume-to-capacity ratio over lane groups as used in signal timing practice~\cite[Ch.~3]{koonce2008signal}: the smallest total green share that any timing of the program's own phases needs for the demand, divided by the green share that remains after lost time at a 120\,s cycle. $X>1$ means that no split of the green among the phases can serve the demand. Two cases need a rule. A lane that several movements share is treated as first in, first out: a vehicle that waits for its movement blocks those behind it, so every movement with demand on the lane needs green for the whole flow of the lane. A movement that several phases serve is satisfied by the sum of their green shares. Lanes that serve only right or only left turns count with factors 0.85 and 0.95, and each green phase loses 2\,s at its start in addition to its yellow and all-red time (the stage in which every approach has red). The minimum green of 5\,s applies only in step~2. The conditioning first caps each lane at the simulator's capacity at 50\,\% green (669\,veh/h), then computes $X$ for the capped demand and multiplies the whole demand of an intersection by one factor $\min(1,0.9/X)$ (1 where $X=0$), so that the pattern over approaches and turns is kept. An intersection with a ratio between 0.85 and 0.95 is regarded as operating near its capacity~\cite[Ch.~3]{koonce2008signal}. Users may choose any value. We chose 0.9 for the scenarios of this paper and for the collection of the dataset (Section~\ref{sec:trajectories}).

Fig.~\ref{fig:audit}b and~c show what this step does. Panel~b is the cumulative distribution of $X$ over all intersections for the corrected demand after the lane cap. The intersections to the right of the dashed line at $X=0.9$ are those whose demand the factor reduces: \dzXgtDesign\,\% of all intersections, and at \dzXgtOne\,\% the demand even exceeds what any green split could serve ($X>1$). Panel~c shows that these are mostly the intersections with many phases: the share of intersections whose demand is reduced grows with the number of phases, and so does the share of the demand that is removed there. The cap lowers the demand at \dcCapAll\,\% of all intersections and the factor at \dzScaledAll\,\%. Together the two reduce the demand at \dcEitherAll\,\% of them.

\emph{Step 2: re-timed fixed time.} Conditioning changes the traffic of an intersection strongly, so the released signal program no longer fits it. The second step re-times the fixed-time program of the controlled signal, and only of that signal: the neighbouring signals keep their released programs. Phase order, yellow and all-red stages are kept. The green times give every phase the same degree of saturation~\cite[Ch.~3]{koonce2008signal}, with Ak\c{c}elik's practical cycle time~\cite{akcelik1981traffic} between 40 and 120\,s: the program takes the shortest cycle in this range at which every phase reaches a degree of saturation of 0.85, the lower end of the range regarded as near capacity, and 120\,s where no such cycle exists. The greens are first set to this degree of saturation and raised to 5\,s of effective green where they are shorter. Time left in the cycle is then shared in proportion to the demand of the phases, and a shortfall is taken from the greens above 5\,s. Finally the greens are rounded to whole seconds with the largest-remainder method, which keeps the cycle length and changes a green by less than 1\,s. The degree of saturation under the rounded greens was not computed again. The released and the re-timed greens of every intersection are in \texttt{static\_all.csv}. The cycle of the controlled signal changes from a median of \dzCycleRelMed\,s to \dzCycleRetMed\,s, and a median of \dzGreenShiftMed\,\% of the cycle is moved between phases. A re-timed program can contain short greens: at \dzRetGreenLtTen\,\% of the intersections its shortest green is below 10\,s. The two steps can also be applied separately if needed.

\textbf{Effect of the conditioning.} Conditioned demand schedules \dzDemandShareT\,\% of the volume of the released generator. With it the median loss falls to \dzNeverMedDAll\,\% on the released signal programs and to \dzNeverMedTAll\,\% with the re-timed program (last two rows of Table~\ref{tab:generator}). More than 10\,\% are still lost at \dzGtTenDAll\,\% and \dzGtTenTAll\,\% of the intersections, and more than half at \dzGtHalfDAll\,\% and \dzGtHalfTAll\,\%. Re-timing the controlled signal thus accounts for a large part of the gain. At \dzRetimeBetter\,\% of the intersections the loss is lower with the re-timed program than with the released one and at \dzRetimeWorse\,\% it is higher (differences above half a percentage point). Where the demand was reduced, the median gain is \dzRetimeGainMed{} percentage points. Fig.~\ref{fig:loss}a shows the whole distribution: with each step more intersections lose little, and the group that loses more than half almost disappears. With the corrected generator and without conditioning, the loss grows steeply with the number of signal phases, to a median of \dzNeverMedCHi\,\% at five or six phases. Conditioning and re-timing remove most of this dependence (Fig.~\ref{fig:loss}b).

\begin{table}[H]\centering
\caption{\textbf{Generator settings.} Each row includes the rows above it. Demand: scheduled vehicles relative to the released generator. Demand is the sum over the intersections. Loss: share of the vehicles scheduled in a 2\,h window that never entered the network, under each intersection's fixed-time program. All \dzN{} intersections were simulated, and the statistics cover the \dzNstat{} with at least 100 scheduled vehicles in the window under the corrected generator. The last two rows are steps 1 and 2 of the optional capacity conditioning. The logged episodes use the last row. The released row follows the released rules, except that ties in the order of exits (error~3) are broken by exit name, so that it can be reproduced.}\label{tab:generator}
\footnotesize\setlength{\tabcolsep}{3.5pt}\begin{tabular}{@{}llrrrr@{}}\toprule setting & change & demand (\%) & median loss (\%) & $>10$\,\% & $>50$\,\% \\ \midrule
released & released rules, exit ties by name & 100 & 20.9 & 61 & 15.8 \\
corrected & four errors corrected & 93 & 20.1 & 62 & 12.6 \\
+ conditioned demand & 1: demand conditioned on capacity & 71 & 12.6 & 56 & 0.7 \\
+ re-timed fixed time & 2: fixed time of the controlled signal re-timed & 71 & 5.4 & 41 & 0.4 \\
\bottomrule\multicolumn{6}{@{}l}{\footnotesize $>10$, $>50$\,\%: share of intersections (\%) that lose more than this share of their scheduled vehicles.}\end{tabular}

\end{table}

\textbf{What remains.} The last setting does not make every intersection free of loss. The conditioning considers the controlled signal only. The neighbouring signals keep their IZ programs and short lanes can block, which are possible reasons that we did not test. This is why the selection of the 100 intersections applied a loss screen (Section~\ref{sec:trajectories}), and why users who draw other intersections should apply one. The release lists the simulated loss of every intersection under every setting. A lower loss after reducing the scheduled demand shows that the scenario is internally consistent. It does not show that the conditioned demand is closer to the traffic of the real intersection, for which no counts by movement exist. Section~\ref{sec:scenval} tests how far these results depend on the simulator settings, the demand seed and the step length.

\subsection{Trajectories: episodes at 100 intersections}\label{sec:trajectories}
\begin{figure}[H]\centering\begin{tikzpicture}\begin{groupplot}[group style={group size=3 by 1, horizontal sep=15mm}, ds3, width=0.26\linewidth, height=3.8cm]\nextgroupplot[title={(a) Origin}, ybar stacked, bar width=9pt, ymin=0, symbolic x coords={2-3,4,5-6}, xtick=data, xticklabels={2--3,4,5--6}, xlabel={signal phases}, ylabel={intersections}, xmajorgrids=false, enlarge x limits=0.25, legend style={at={(0.5,-0.42)}, anchor=north, legend columns=1}, area legend]\addplot[draw=white, line width=0.3pt, fill=dsBlue] coordinates {(2-3,44) (4,21) (5-6,6)};\addlegendentry{first draw}\addplot[draw=white, line width=0.3pt, fill=dsCyan] coordinates {(2-3,0) (4,4) (5-6,17)};\addlegendentry{added (step 3)}\addplot[draw=white, line width=0.3pt, fill=dsRed] coordinates {(2-3,0) (4,4) (5-6,4)};\addlegendentry{replacement (step 4)}\nextgroupplot[title={(b) Phases}, ybar, bar width=4pt, ymin=0, xtick={2,...,6}, xlabel={signal phases}, ylabel={intersections (\%)}, xmajorgrids=false, enlarge x limits=0.15, legend style={at={(0.5,-0.42)}, anchor=north, legend columns=1}, area legend]\addplot[draw=none, fill=dsPurple] coordinates {(2,27.04) (3,48.71) (4,20.67) (5,3.02) (6,0.5675)};\addlegendentry{after the filter (9{,}339)}\addplot[draw=none, fill=dsBlue] coordinates {(2,14) (3,30) (4,29) (5,24) (6,3)};\addlegendentry{selected (100)}\nextgroupplot[title={(c) Cities}, xbar stacked, bar width=5pt, xmin=0, ytick={0,...,9}, yticklabels={{Atlanta},{Boston},{Chicago},{Dallas},{Houston},{Los Angeles},{New York},{Salt Lake City},{San Francisco},{Seattle}}, y dir=reverse, ymin=-0.6, ymax=9.6, ymajorgrids=false, xlabel={intersections}, legend style={at={(0.5,-0.42)}, anchor=north, legend columns=3}, area legend, xshift=6mm, xmax=17, width=0.26\linewidth]\addplot[draw=white, line width=0.3pt, fill=dsPGa] coordinates {(4,0) (2,1) (8,2) (1,3) (3,4) (6,5) (7,6) (1,7) (10,8) (2,9)};\addlegendentry{2--3 phases}\addplot[draw=white, line width=0.3pt, fill=dsPGb] coordinates {(1,0) (1,1) (3,2) (4,3) (1,4) (6,5) (3,6) (2,7) (4,8) (4,9)};\addlegendentry{4 phases}\addplot[draw=white, line width=0.3pt, fill=dsPGc] coordinates {(2,0) (3,1) (5,2) (3,3) (3,4) (1,5) (4,6) (1,7) (2,8) (3,9)};\addlegendentry{5--6 phases}\end{groupplot}\end{tikzpicture}
\caption{\textbf{The 100 selected intersections.} (a) Origin of the selected intersections by phase group: first draw, added in step~3, or replacement in step~4. (b) Share of intersections by number of signal phases after the filter (\dsCohort{} intersections) and in the selection. (c) Selected intersections per city.}
\label{fig:sites}\end{figure}
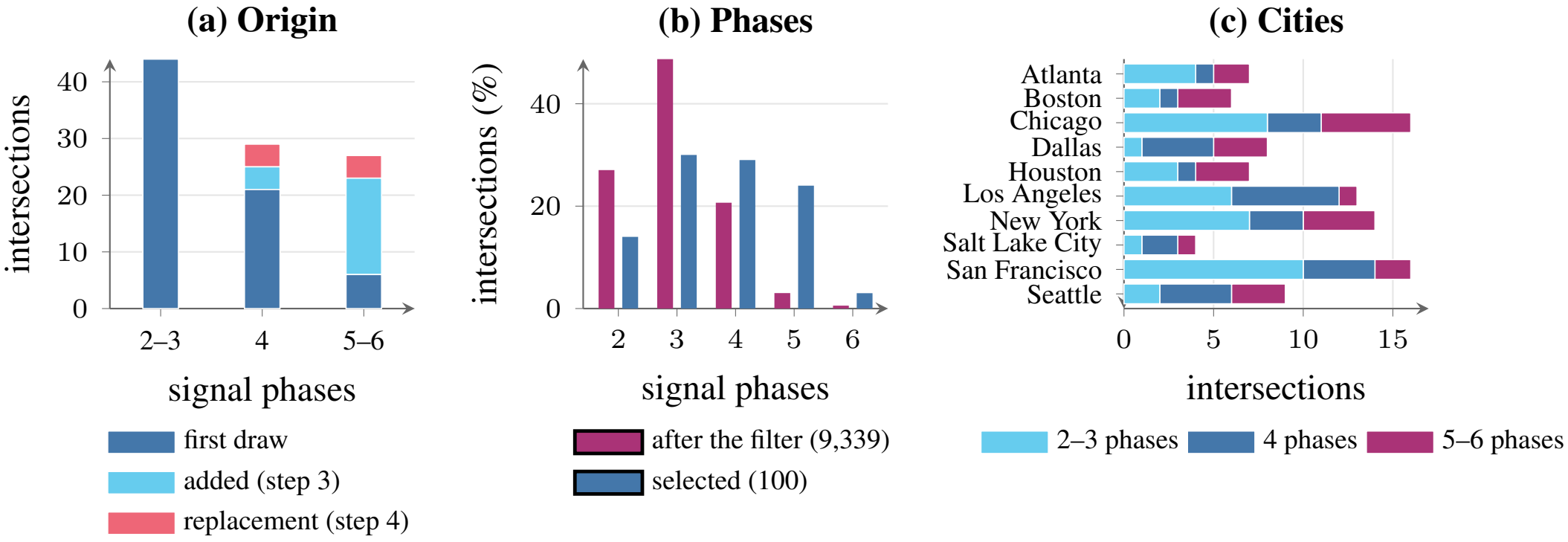

\textbf{Selection.} We selected 100 intersections for the logged episodes. We group intersections by their number of signal phases into three \emph{phase groups}: 2--3, 4 and 5--6 phases. The number of phases orders the intersections by difficulty. Over the 100 selected intersections the car delay under fixed time rises with it (rank correlation \pgRhoFT), and the three groups explain \pgExplThree\,\% of the variance of the logarithm of this delay between the intersections, against \pgExplFive\,\% for the five phase counts taken separately. The set is meant for studies of learned signal control, which leads to four requirements: (i) it covers the cities and layouts of IZ, (ii) its demand is served in simulation, (iii) it contains enough intersections with many phases, and (iv) control makes a difference at every intersection. We first filtered out intersections that are too small for a study of signal control with bus priority: \dzDegenerate{} intersections have a single approach and a single green phase, so their signal has nothing to decide (a different set from the \dzNoDemand{} intersections without demand in Section~\ref{sec:scenarios}; ten intersections belong to both), and of the remaining \numRecords{} we kept those with at least three approaches, seven incoming lanes and two green phases, which leaves \dsCohort{} intersections. From these we built the set in four steps, one for each requirement. Fig.~\ref{fig:sites} shows the result: where the selected intersections come from (panel~a), how their phase counts compare with those of the filtered intersections (panel~b) and how they are spread over the cities (panel~c). Each step was added when the study showed that it was needed, and since every intersection requires trained policies and logged episodes, we replaced the intersections that a new rule excluded instead of drawing the whole set again. The release records every step, seed and replaced intersection.
\begin{enumerate}
\item \emph{Coverage.} We started from 100 of these intersections drawn at random over strata of city, phase count and demand imbalance. The demand imbalance measures how unevenly the demand is spread over the green phases. With $p_i$ the share of the demand that phase $i$ of $n$ phases serves, it is $1+\sum_i p_i\ln p_i/\ln n$, one minus the normalized Shannon entropy of the shares. It is 0 when the demand is spread evenly and 1 when one phase serves all of it. Such a draw mirrors IZ.
\item \emph{Demand that is served.} Conditioning limits the demand at the controlled signal, but neighbouring signals and short lanes can still block the inflow (Section~\ref{sec:scenarios}). At an intersection that loses a large part of its vehicles before they enter, delay is measured on the vehicles that happen to get in, and controllers cannot be compared fairly. We simulated every candidate under fixed time on one demand realization that is not in the logs (route 6631) and removed those that lost at least 15\,\% of their scheduled vehicles. We chose this limit from the distribution of the loss, to keep as many intersections with five or six phases as possible while the lost traffic stays small: with capacity conditioning \selPassFifteenHi\,\% of the filtered intersections with five or six phases lose less than 15\,\%, against \selPassFiveHi\,\% for a limit of 5\,\%. The rule removed \numLedReleaseRemoved{} of the 100, of which \numLedReleaseRemovedLowPhase{} have two or three phases.
\item \emph{Enough intersections with many phases.} Intersections with five or six phases are rare in IZ (\dsCohortSixShare\,\% of the filtered intersections), so a random draw contains almost none. They are the hardest ones to control, since more phases compete for the same cycle, and a method that is to transfer to them needs examples of them. We therefore filled the free places from a stratified random order of the filtered intersections with four to six phases (seed 20261025, fixed before screening), screened in rank order with the same loss rule and fixed quotas per phase count. Of \numLedHighPhaseScreened{} candidates, \numLedHighPhaseAdded{} were accepted.
\item \emph{Room for control.} At a saturated intersection that is fed by fixed-time neighbours, vehicles arrive in dense, regular platoons on all approaches. A well-timed fixed plan is then close to the best any single controller can do, and such an intersection cannot distinguish between methods. We compared the best classical controller with fixed time and removed the \numLedRuleBDropped{} intersections that are at the design saturation ($X=0.9$), have at least four phases and at which the best classical controller gains less than 15\,\% (\numLedRuleBDroppedNew{} of them had come from step~3). The gain is measured on five demand realizations that are not in the logs (the tuning routes 6636--6640, see \emph{Demand realizations}) with the score $0.5\,D_{\rm bus}/D_{\rm bus}^{\rm FT}+0.5\,D_{\rm car}/D_{\rm car}^{\rm FT}$ of mean bus and car delay relative to fixed time, for the best classical controller at that intersection: max pressure, max pressure with a bus-priority term (MP-TSP) at ten setpoints, or rule-based TSP with and without early green (red truncation) (all described under \emph{Controllers}). With a threshold of 10 or 20\,\% the rule would have removed \dselRuleBTen{} or \dselRuleBTwenty{} intersections. They were replaced in rank order within the same phase group from a second random order (seed 20261028, fixed before screening). The replacements were screened with the loss rule of step~2 only. The gain rule was not applied to them again, so the set is not guaranteed to satisfy it at these eight intersections. This rule was set after the classical results at these intersections had been seen.
\end{enumerate}
The final list holds \dsPGtwothree, \dsPGfour{} and \dsPGfivesix{} intersections with 2--3, 4 and 5--6 phases. Intersections with five or six phases make up a far larger share of the selection than of the filtered intersections (Fig.~\ref{fig:sites}b). The set is therefore deliberately enriched for served demand, for many phases and for room for adaptive control. It suits comparisons of controllers but does not estimate benefits over IZ as a whole. The release keeps every candidate, its rank, the reason of every exclusion and the seeds, so that unfiltered sets can be drawn.

Table~\ref{tab:programs} summarizes the 100 selected intersections by phase group. The upper rows describe the re-timed fixed-time program of the controlled signal: its cycle, the time per cycle that is lost to yellow, all-red and the start of each green, and its shortest, median and longest green. The lower rows describe the layout and the demand: the number of approaches and incoming lanes, the conditioned demand, the degree of saturation $X$, the shares of left-turning, straight and right-turning traffic, and the number of fixed-time signals around the controlled one. The last row counts the intersections in three groups of car delay under fixed time. The table shows how the groups differ: most intersections with two or three phases run short cycles well below the design saturation, whereas nearly all with four or more phases run the longest cycle of 120\,s at $X=0.9$ and lie in the middle or high delay group.

\begin{table}[H]\centering
\caption{\textbf{The 100 selected intersections by phase group:} median (range) over the intersections of a group, whose number is given in the header. Demand and degree of saturation $X$ with capacity conditioning, after the conditioning factor. Last row: intersections per group of car delay under fixed time (low: below 69\,s per trip, high: above 174\,s).}\label{tab:programs}
\small\begin{tabular}{@{}lccc@{}}\toprule & 2--3 phases (44) & 4 phases (29) & 5--6 phases (27) \\ \midrule
cycle (s) & 46 (40--120) & 120 (40--120) & 120 (86--120) \\
lost time per cycle (s) & 15 (10--27) & 20 (20--36) & 25 (25--36) \\
shortest green (s) & 8 (7--45) & 7 (7--26) & 7 (7--19) \\
median green (s) & 20 (7--69) & 27 (7--43) & 19 (7--24) \\
longest green (s) & 24 (8--72) & 38 (7--69) & 31 (22--64) \\
approaches & 4 (3--6) & 5 (4--8) & 5 (5--8) \\
incoming lanes & 10 (7--18) & 12 (7--24) & 12 (8--16) \\
demand (veh/h) & 1542 (126--4499) & 1922 (104--4759) & 1537 (988--2130) \\
degree of saturation & 0.54 (0.04--0.90) & 0.90 (0.05--0.90) & 0.90 (0.68--0.90) \\
left / straight / right (\%) & 7/84/10 & 10/80/13 & 8/82/10 \\
fixed-time signals around it & 16 (5--24) & 18 (15--32) & 20 (14--29) \\
intersections by fixed-time car delay (low/mid/high) & 32/11/1 & 3/12/14 & 0/11/16 \\
\bottomrule\end{tabular}

\end{table}

\textbf{Simulation.} All episodes were simulated with SUMO~1.25.0~\cite{lopez2018microscopic}. An episode simulates 3\,h: a 1\,h run-up under the fixed-time program fills the network, and the following 2\,h are controlled by the logged controller and recorded. One signal per scenario is controlled. The \numSignalsMin{} to \numSignalsMax{} other signals of the network (median \numSignalsMed{} at the 100 selected intersections) keep fixed programs. Vehicles follow IZ's driver model, its parameters for acceleration, headway and speed. Right turn on red is allowed. Pedestrians are not modelled.

The simulation step strongly affects the run time: halving it doubles the number of steps SUMO has to compute. We use 0.5\,s, the step that IZ uses and sets as its default~\cite{jayawardana2025intersectionzoo}, not the common 1\,s. IZ's drivers keep time headways of about 0.3\,s (parameter \texttt{tau}), and SUMO's documentation warns that collisions may occur when this value is lower than the simulation step, because a vehicle reacts to the traffic state of the previous step~\cite{sumodocs}. Even at 0.5\,s a few collisions occur. A shorter step reduces them further but increases the simulation time (Section~\ref{sec:scenval}).

Two SUMO mechanisms remove vehicles and are counted in the records. A vehicle that cannot be inserted within 100\,s of its scheduled departure is discarded. A vehicle that has been blocked for a long time is \emph{teleported}: SUMO takes it off the road and re-inserts it on the next free edge of its route. Teleporting is SUMO's built-in handling of gridlock and is active by default after 300\,s of waiting~\cite{sumodocs}. Without it, one blocked vehicle can block an approach for the rest of a run. We raised the limit to 650\,s, more than twice the maximum red time of 300\,s, so that SUMO does not remove a queue that a controller has caused, which would hide the delay of that queue.

\textbf{Buses.} IZ has buses only as a small share of its vehicle mix, without lines or timetables. We use the bus generation of our earlier study~\cite{adam2026preference} with the same parameters. A wrapper around the generator removes IZ's buses and adds four bus lines per scenario with headways drawn between 300 and 900\,s and departure offsets between $-120$ and $+600$\,s. The remaining traffic is rescaled so that the total number of vehicles is unchanged. Bus stops and dwell times are not simulated. The corresponding fields exist in the schema and are constant.

\textbf{Demand realizations.} A \emph{route} is one realization of the whole car and bus demand of an intersection, identified by a route seed. It is not one of the four bus lines. The bus timetable uses the timing seed route\,+\,1000. The logged episodes use the 20 routes 6611--6630. Any other seed gives demand that is not in the logs and can serve for evaluation (\emph{Splits} in Section~\ref{sec:usage}).

\textbf{Controllers.} The control interface is the one of our earlier study~\cite{adam2026preference}, which trained RL policies with a bus weight at single intersections. The decision interval, the choice among the green phases of the signal program and the green limits of the classical controllers are the same as there. New are the following: the RL policies receive the set of feasible phases as a mask instead of a penalty for an infeasible choice, they use wider green limits, a maximum-red rule protects phases from being starved, the second objective is car delay instead of the delay of all vehicles, the all-red stages of the program are kept, and the simulation step is 0.5\,s instead of 1\,s. A controller chooses the next green phase every 4\,s. Choosing the active phase extends it. Choosing another one inserts a yellow and, where the program has them, all-red stages. The yellow differs between the controllers (Table~\ref{tab:controllers}): fixed time and rule-based TSP keep the yellow of the program, which is longer than 3\,s at 38 of the 100 intersections, the RL policies switch with 3\,s, and max pressure and MP-TSP, configured with 3\,s as well, switch with an effective 2.5\,s at the 0.5\,s step. A phase is feasible only within the controller's green limits, and the feasible-action mask is logged at every decision. We call each logged controller configuration an \emph{arm}. The release stores 17 arms: three RL arms, one for each training seed, and 14 classical controllers. Each RL arm is one trained policy per intersection (300 policies in total) that was evaluated at five bus weights. A route thus has 29 episodes per intersection: 15 from the three RL policies at five bus weights each and 14 from the classical controllers.

\emph{Per-site RL policies.} At each intersection a deep Q-network (DQN) with two objectives and the preference between them as an input was trained online. The learning algorithm is envelope Q-learning~\cite{yang2019generalized}, with the network and the training procedure of~\cite{adam2026preference} and action masking in place of the infeasibility penalty used there. Each policy was trained for 250{,}000 decisions with discount 0.975, three times with different seeds. Its two objectives are bus delay and car delay, and a bus weight $w$ sets the trade-off at run time. Each of the 300 final policies was run greedily, always taking the phase with the highest value, at $w\in\{0.4,0.5,0.6,0.7,0.8\}$ on each of the 20 routes. These policies use green limits of 10 and 120\,s and a rule that forces a phase that has been red for 300\,s.

\emph{Classical controllers.} The classical controllers are (i) fixed time (the re-timed program), (ii) rule-based TSP, which extends the green for a detected bus~\cite{skabardonis1998control}, (iii) max pressure~\cite{varaiya2013max}, which serves the phase with the largest difference between the queues upstream and downstream of its movements, and (iv) max pressure with a bus-priority term (MP-TSP). MP-TSP rates each phase $p$ by its pressure $P_p$, the number of queued vehicles upstream minus downstream of the movements that $p$ serves, and by a bus term $B_p$, the sum of the scores of the detected buses that $p$ would serve. A bus that moves at $v\leq0.1$\,m/s scores 1, whatever its distance. For a faster bus at distance $d$ from the stop line, its time to the line is $T=d/\max(v,0.5\,\text{m/s})$, and it scores $1/(1+T)$ if $T\leq25$\,s and 0 otherwise. A \emph{setpoint} $\sigma\in[0,1]$ weighs the two terms, and the phase with the highest value of $(1-\sigma)P_p/\max(1,\max_j|P_j|)+\sigma B_p/\max_j B_j$ is chosen. Without a counted bus ($B_p=0$ for every phase) the phase with the highest pressure is chosen. Ties go to the higher pressure, then to the phase that follows the active one sooner in the program order, then to the lower phase index. $\sigma=0$ gives plain max pressure. At $\sigma=1$ the bus term decides, with the same fallback to pressure and the same tie rules. The logs contain MP-TSP at ten setpoints $\sigma=0.1,\ldots,1.0$ and in one earlier configuration with $\sigma=0.75$ and without the maximum-red rule, which we call the original MP-TSP. Max pressure and MP-TSP use the green limits of 20 and 50\,s of our earlier study~\cite{adam2026preference}. Rule-based TSP is configured with the same limits, but it runs the re-timed fixed-time program and only extends its green for a detected bus, so it keeps the program's own greens, which can be shorter than 10\,s. Max pressure and the ten setpoint arms use the 300\,s maximum-red rule, like the RL policies. Fixed time and rule-based TSP never leave a phase red that long (longest red \dmrFT{} and \dmrTSP\,s). The original MP-TSP has no such rule (Section~\ref{sec:coverage}). Each arm was run once per route.

\begin{table}[H]\centering
\caption{\textbf{Logged controllers.} Each intersection contributes three trained RL policies, each evaluated at five bus weights, and 14 classical controller configurations. This gives 29 episodes per route, 580 per intersection and 58{,}000 in total. Yellow: the effective yellow at a phase change (program: the yellow of the re-timed fixed-time program, longer than 3\,s at 38 intersections). Rule-based TSP runs the program and extends a green for a detected bus. It is configured with limits of 20 and 50\,s, which do not bound the program's greens.}\label{tab:controllers}
\small\begin{tabular}{@{}llcccr@{}}\toprule controller & evaluations per route & green limits (s) & yellow (s) & max.\ red 300\,s & episodes \\ \midrule
per-site RL & 3 seeds $\times$ 5 bus weights & 10 / 120 & 3.0 & yes & 30{,}000 \\
fixed time & 1 & re-timed program & program & -- & 2{,}000 \\
rule-based TSP & 1 & program + extension & program & -- & 2{,}000 \\
max pressure & 1 & 20 / 50 & 2.5 & yes & 2{,}000 \\
MP-TSP, setpoints & 10 ($\sigma=0.1,\ldots,1.0$) & 20 / 50 & 2.5 & yes & 20{,}000 \\
MP-TSP, original & 1 & 20 / 50 & 2.5 & -- & 2{,}000 \\
\midrule all & 29 & & & & 58{,}000 \\
\bottomrule\end{tabular}

\end{table}

\textbf{Logging.} A logger inside the simulation environment recorded three tables per episode: (i) at every decision the signal state, the timing state, the feasible-action mask, the requested and the executed action and the reward components (\emph{decision table}), (ii) at every decision a snapshot of every vehicle within 250\,m of the stop line on an incoming lane, with lane, movement, distance, speed, waiting time, accumulated delay and, for buses, route and schedule deviation (\emph{vehicle table}), and (iii) once per vehicle its entry and exit time and its delay, with a flag for vehicles that had not left the region at the end or were teleported (\emph{crossing table}). Static information about the intersection (lanes, movements, phases and which phase serves which movement) was written once per intersection. The release stores these tables in a compact form without the columns that can be computed (Section~\ref{sec:structure}).

\textbf{Logged reward.} The reward that the RL policies were trained on is one possible objective among those a user can compute. The release does not store it but its inputs, and its code reproduces every logged value (Section~\ref{sec:format}). For a vehicle $i$ that has spent $\tau_i$ seconds in the 250\,m region, the in-region delay is $d_i=\max(0,\tau_i-250/v_{\max,i})$ with $v_{\max,i}$ the speed limit of its lane: it stays zero until the vehicle has been in the region longer than its free-flow time and equals the vehicle's delay when it leaves. With $V_c(t)$ the vehicles of class $c$ (buses or cars) in the region at decision $t+1$, 4\,s after the action of decision $t$, the stages of the reward of decision $t$ are
\begin{align}
r^{\rm raw}_c&=-\frac{1}{|V_c|}\sum_{i\in V_c}d_i, & r^{\rm norm}_c&=\frac{r^{\rm raw}_c-m_c}{M_c-m_c},\\
p&=\kappa\,\frac{\max\bigl(0,\mathrm{CVaR}_{0.1}(\{d_i\}_{i\in V_{\rm car}})-120\bigr)}{s}, & r_c&=\mathrm{clip}\bigl(r^{\rm norm}_c-p,\,-600,\,100\bigr),
\end{align}
where $r^{\rm raw}_c=0$ if no vehicle of the class is in the region, $\mathrm{CVaR}_{0.1}$ is the mean of the worst 10\,\% of the car delays, $\kappa=0.25$, and the range $[m_c,M_c]$ and the scale $s$ are per-intersection constants from three calibration runs (fixed-time run-up followed by random feasible actions), stored with the data. They are the same in every episode of an intersection, and the learning view uses them as the reward units of the intersection (\texttt{sites.parquet}). The values of row $t$ are measured after the action of row $t$ has been executed, 4\,s later, whereas the state, the mask and the vehicle snapshot of row $t$ are those before the action. A transition thus combines row $t$ with the state of row $t+1$. The last row of an episode ends at the fixed horizon (a truncation, not a terminal state). The same components are stored for the episodes of the classical controllers, although these controllers did not use them. The original logs also hold two scalars: \texttt{scalar\_reward}, the sum of the components of the reward vector, and \texttt{behavior\_scalar\_reward}, the dot product of the behaviour preference $(w,1-w)$ with the penalized objectives. The release does not store them but keeps the inputs from which both can be computed.

\textbf{Learning view.} The tables are independent of any learning method. For convenience the code of the release builds one \emph{learning view} from them, a set of arrays that a learner can read directly. The view describes an intersection by its movements and its candidate phases. A \emph{movement} is one permitted path through the intersection, from an incoming lane to an exit. For each decision the view holds 15 features for each movement and 7 features for each candidate phase (Table~\ref{tab:features}), the phase-to-movement incidence matrix, which states which phase serves which movement, the feasible-action mask, the executed action and the two-objective reward. The movement features describe the traffic and the nearest bus on the movement, and the phase features describe the state of the signal and the traffic that a phase would serve. The view contains no feature that is derived from several of these. Users can combine the listed features into others, such as the total queue on the movements that a phase serves. The pressure used by our max-pressure controllers cannot be rebuilt this way, because it also needs the queues on the outgoing lanes, which the vehicle table does not contain. Features use only information available at the decision time. The view expresses the timing features and the mask of every episode under green limits of 10 and 120\,s.

\begin{table}[H]\centering
\caption{\textbf{Features of the learning view.} $C=250/7.5$ vehicles is the number of vehicles that fit on 250\,m of one lane. Bus features refer to the bus on the movement that is nearest to the stop line and are 0 without a bus. Timing features of a phase are 0 unless the phase is the active one.}\label{tab:features}
\footnotesize\begin{tabular}{@{}llL{9.6cm}@{}}\toprule
 & feature & definition \\ \midrule
movement & vehicle density & vehicles of the movement in the 250\,m region, divided by $C$ \\
 & queue density & those slower than 1\,m/s, divided by $C$ \\
 & mean delay & mean in-region delay of the vehicles relative to their free-flow time, divided by 30 \\
 & tail delay & mean of the largest 10\,\% of these relative delays, divided by 30 \\
 & idle emissions & sum of the idle CO$_2$ emission estimates of the vehicles, divided by 1{,}000 \\
 & lane length, speed limit & length of the incoming lane relative to 250\,m, speed limit relative to 20\,m/s (static) \\
 & bus density & buses of the movement, divided by $C$ \\
 & bus distance, bus arrival time & one minus the distance to the stop line relative to 250\,m, distance divided by speed relative to 300\,s \\
 & schedule deviation & deviation of the bus from its timetable, shifted and scaled to 0 to 1 for $-120$ to $+600$\,s \\
 & bus occupancy & passengers on the bus, divided by 50 (constant in this release) \\
 & three dwell features & stop probability, mean and spread of the dwell time (0 in this release, no stops) \\ \addlinespace
phase & active phase & 1 for the phase that is green or was green last \\
 & time since last green & seconds since the phase was last green, divided by 300 \\
 & time in phase & green time of the active phase, divided by the maximum green \\
 & minimum green elapsed & 1 if the active phase has been green for the minimum green \\
 & maximum green remaining & remaining green of the active phase, divided by the maximum green \\
 & served vehicle density & mean vehicle density of the movements that the phase serves \\
 & served bus density & mean bus density of the movements that the phase serves \\
\bottomrule\end{tabular}
\end{table}

\emph{Two masks.} Users who choose actions from the data should distinguish two masks. The \texttt{action\_mask} of the decision table records the phases that were permitted to the logged controller at the time of collection, including the 300\,s maximum-red rule where the controller has it. The mask of the learning view is recomputed from the green limits of 10 and 120\,s alone and omits the maximum-red rule. In the replayed RL episodes (Section~\ref{sec:roundtrip}) the view therefore permits additional phases at \dvMaskRLSteps{} of 900{,}000 decisions (0.41\,\%), in \dvMaskRLEpisodes{} of 500 episodes. An example is decision 1{,}036 of episode 32{,}521 (Los Angeles 827, RL seed 5611, route 6611, $w=0.5$): the second of four phases had been red for 300\,s, the logged mask permits only this phase, the view's mask permits all four, and the policy executed the second phase. The view therefore holds a second mask, \texttt{action\_masks\_max\_red}, which adds the maximum-red rule. We randomly selected one RL episode per intersection. Across all 180{,}000 decisions in these 100 episodes, the reconstructed mask including the 300\,s maximum-red rule agreed with the logged mask. A controller that acts on the first mask should apply the maximum-red rule itself when it controls a signal. A learner that is to be evaluated under the rules of the RL policies should train and act with \texttt{action\_masks\_max\_red}.

One point should be noted. The re-timed fixed-time programs can contain greens shorter than 10\,s (above), and rule-based TSP follows the same programs. Episodes with such greens cannot be expressed under a minimum green of 10\,s, because their logged actions would be infeasible. They are \dvViewExcluded{} of the \dsEpisodes{} episodes, all from these two arms. They are part of the records and can be used with a view that has a shorter minimum green. The view leaves them out, so it keeps \dvSupFT\,\% of the 2{,}000 fixed-time episodes, \dvSupTSP\,\% of the 2{,}000 rule-based TSP episodes and all episodes of the other 15 arms. The builder of the view writes the excluded episodes with intersection, arm and route to \texttt{excluded\_episodes.csv}. The reason is the same for all of them: at least one logged action is infeasible under a minimum green of 10\,s. The validation flag of the splits (Section~\ref{sec:usage}) is defined per intersection and route and therefore applies to the excluded episodes as well.

\section{Structure of the Dataset}\label{sec:structure}
The dataset is deposited at \datarepo~\cite{adam2026datarepo} as release 1.0.0. It holds \drTotalGB\,GB in \drFiles{} files. The simulation logger wrote one folder with three tables for every episode, \drArchiveGB\,GB in total. For the release these logs were converted into a compact form that is about \drFactor{} times smaller: one file per intersection and table, no value stored twice, no column that can be computed from others, and numerical types that match the physical resolution of each quantity. Every column of the original logs can be reconstructed from the release, exactly or within the resolution stated below (Section~\ref{sec:format}). Table~\ref{tab:sizes} gives the size of each component, and Table~\ref{tab:fields} the columns of the three main tables.

\textbf{Layout.} All tables are Parquet files.
\begin{itemize}
\item \texttt{decisions/<city>\_\_<id>.parquet}, \texttt{vehicles/\ldots} and \texttt{crossings/\ldots}: the three tables of the trajectories, one file per intersection. The rows of an episode are contiguous.
\item \texttt{episodes.parquet}: one row per episode (\drEpisodes{} rows) with the intersection, the controller arm, the route, the bus weight, the seeds, the identity of the RL checkpoint, the software revisions, the SHA-256 hashes (fingerprints of the file contents) of the network and route files, the green limits, the constants of the logged reward, SUMO's vehicle counters and the row range of the episode in each of the three tables.
\item \texttt{sites.parquet}: one row per intersection with city, number of phases, phase group, fold, origin in the selection and the reward units of the learning view.
\item \texttt{route\_vehicles.parquet} and \texttt{lanes.parquet}: the vehicles of every route (identifier, bus or car, occupancy, bus line) and the lanes of every intersection, to which the vehicle table refers by number.
\item \texttt{static/<city>\_\_<id>.json} and \texttt{networks/}: lanes, movements, phases, signal states and the phase-to-movement incidence of each intersection, and its SUMO network.
\item \texttt{configs/}: one configuration template per controller arm, from which an episode can be simulated again together with its row in \texttt{episodes.parquet}.
\item \texttt{checkpoints/}: the 300 per-site RL policies.
\item \texttt{scenarios/}: for every one of the \dsIZsites{} IZ intersections the static audit (errors that apply, degree of saturation, conditioning factor) and the simulated loss under each generator setting, the selection records of the 100 intersections, and the route and timing seeds of every split.
\end{itemize}

\begin{table}[H]\centering
\caption{\textbf{Components and sizes of release 1.0.0} (\dsEpisodes{} episodes, decimal gigabytes).}\label{tab:sizes}
\small\begin{tabular}{@{}lrrrr@{}}\toprule
component & columns & rows (million) & size (GB) & bytes per row \\ \midrule
decision table & \drDecCols & \drDecRowsM & \drDecGB & \drDecBytesRow \\
vehicle table & \drVehCols & \drVehRowsM & \drVehGB & \drVehBytesRow \\
crossing table & \drCroCols & \drCroRowsM & \drCroGB & \drCroBytesRow \\
\begin{tabular}[t]{@{}l@{}}episode, site, route and lane tables, static files,\\ networks, configurations, scenarios\end{tabular} & & & \drOtherGB & \\ \midrule
total & & & \drTotalGB & \\
\bottomrule\end{tabular}
\end{table}

\textbf{Decision table.} One row per decision, 1{,}800 per episode (first block of Table~\ref{tab:fields}). It stores what the controller did and the state of the signal: the active and the previous green phase, the time in the phase, the remaining maximum green, the feasible-action mask as a bit field, the requested and the executed phase, the kind of action, the time since each phase was last served and the signal state. Row $t$ holds the state, the mask and, in the vehicle table, the snapshot immediately before the action of row $t$. The reward computed for row $t$ covers the 4\,s that follow this action. For a transition inside an episode, the next state is row $t+1$ of the same episode. The last row of an episode ends at the fixed time horizon, and the next episode is a separate trajectory. An episode thus ends by a time limit and not in a terminal state of the traffic. The reward of the last decision (step 1{,}799) is measured at 10{,}800\,s, after the last stored snapshot. Its inputs, the signed raw objectives (the negative mean bus delay and the negative mean car delay) and the car-delay tail at that time, are stored per episode in \texttt{episodes.parquet} (\texttt{raw\_last\_bus}, \texttt{raw\_last\_car}, \texttt{tail\_last}), so all 1{,}800 rewards of an episode can be computed. No vehicle snapshot exists for 10{,}800\,s, and therefore no observation that follows the last decision. The loader and the learning view return 1{,}800 observations, actions and rewards per episode and no terminal flag. A learner that bootstraps from the next state can use the last reward in a return, but it has no next observation for the last transition and should treat it as cut off by the time limit, not as terminal. The mask is the one that was permitted to the logged controller, including its maximum-red rule (\emph{Two masks} in Section~\ref{sec:trajectories}). \texttt{requested\_action} is the phase an RL policy requested, equals the executed action for fixed time and rule-based TSP, and is empty for the max-pressure family (max pressure, the ten setpoints and the original MP-TSP), whose logic runs inside the signal controller.

\textbf{Vehicle table.} One row for every vehicle in the 250\,m region at every decision, a median of \dsVehMedK{} thousand rows per episode and most of the volume. A row gives the lane, the incoming lane of the controlled signal to which the vehicle is mapped, its signal link, the distance to the stop line, speed, acceleration, SUMO's waiting time and time loss, the time at which the vehicle entered the region and, for buses, the schedule deviation. A vehicle can leave the region and enter it again, so the entry time is stored with every row.

\textbf{Crossing table.} One record per episode and vehicle that entered the region, whether it completed the crossing or not, with the entry time, the exit time, the entry lane, SUMO's time loss at exit, and the outcome: completed, still in the region when the window closed, or teleported. We call a record of the last two kinds \emph{censored}, because the crossing time of the vehicle is not known. For vehicles that did not complete the crossing it gives the last time and distance at which they were seen. Vehicles that never entered the region have no record. A vehicle has a single record even if it enters the region more than once. This is rare: in 30 episodes at three intersections that we examined (about 60{,}000 vehicles), none did.

\begin{table}[H]\centering
\caption{\textbf{Columns of the three tables} with their resolution. Identifiers are small integers that refer to the episode, route, lane and static tables. The file \texttt{LAYOUT.md} of the release lists every column with its type and the formula of every computed quantity.}\label{tab:fields}
\footnotesize\begin{tabular}{@{}lL{6.6cm}L{7.6cm}@{}}\toprule
table & columns & content and resolution \\ \midrule
decision & \texttt{episode}, \texttt{step} & episode key, decision index 0 to 1{,}799 (time $3600+4\cdot{}$step seconds) \\
 & \texttt{current\_phase}, \texttt{previous\_phase}, \texttt{signal\_state} & green phases, SUMO state string of the controlled signal \\
 & \texttt{time\_in\_phase}, \texttt{max\_green\_remaining}, \texttt{phase\_last\_seen} & timing state, 0.5\,s \\
 & \texttt{action\_mask}, \texttt{requested\_action}, \texttt{executed\_action}, \texttt{action\_type} & feasible phases under the controller's green limits, requested and chosen phase \\
 & \texttt{min\_green\_satisfied}, \texttt{transition\_inserted}, \texttt{is\_yellow}, \texttt{is\_red} and others & flags of the controller and the signal \\ \addlinespace
vehicle & \texttt{episode}, \texttt{vehicle}, \texttt{step} & episode key, vehicle number of the route, decision index \\
 & \texttt{lane}, \texttt{mapped\_lane}, \texttt{link} & position in the layout \\
 & \texttt{distance}, \texttt{speed}, \texttt{accel} & 0.1\,m, 0.001\,m/s, 0.01\,m/s$^2$ \\
 & \texttt{waiting}, \texttt{acc\_waiting}, \texttt{time\_loss}, \texttt{entry\_time} & SUMO waiting times (0.5\,s), time loss (0.1\,s), entry into the region (0.5\,s) \\
 & \texttt{schedule\_dev}, \texttt{eta\_bus}, \texttt{distance\_bus}, \texttt{idle\_co2} & buses: timetable deviation, time and distance to the stop line at full precision. All vehicles: idle emission estimate \\ \addlinespace
crossing & \texttt{episode}, \texttt{vehicle}, \texttt{entry\_lane} & episode key, vehicle number, lane at entry \\
 & \texttt{entry\_time}, \texttt{exit\_time}, \texttt{exit\_step}, \texttt{time\_loss\_exit} & entry and exit (0.5\,s), SUMO time loss at exit (0.01\,s) \\
 & \texttt{censor\_reason}, \texttt{last\_seen\_time}, \texttt{last\_distance} & outcome of the crossing, last observation of an unfinished one \\
\bottomrule\end{tabular}
\end{table}

\textbf{What is computed, not stored.} Delays, queue flags, positions on the lane, the phases that serve a vehicle, the counts of vehicles and buses per decision, and every stage of the logged reward follow from the stored columns by formulas that the release documents and its code implements. The in-region delay of a vehicle, for example, is its time since entry minus the free-flow time of its lane. For steps 0 to 1{,}798 the reward is computed from the vehicle rows of the next decision and the constants in \texttt{episodes.parquet}, for step 1{,}799 from the three stored inputs of the last decision and the same constants. All times lie on the 0.5\,s grid of the simulation and are stored exactly, and everything that enters the reward is exact. Distance, speed, acceleration and time loss are rounded to the resolutions of Table~\ref{tab:fields}. For buses the distance and the time to the stop line are kept at full precision in addition, because the bus features of an observation depend on them.

\textbf{Notes.} The fixed-time, rule-based TSP and original MP-TSP episodes of 92 intersections were logged with an earlier revision of the logging code than the other episodes (recorded per episode). Seventy-six duplicate or incomplete episodes from two collection jobs that were run again were removed before conversion, and the affected episodes keep their original identifiers. For \drCrossExc{} crossings of teleported vehicles that have no row in the vehicle table, the logger recorded a class that deviates from the route file. They are listed in a separate small table (\texttt{crossing\_exceptions.parquet}). The class of the route file (\texttt{route\_vehicles.parquet}) is the correct one for them, and the loader returns it. The 300 RL policies are part of the release (\texttt{checkpoints/}, network weights as plain arrays with a table that maps intersection and seed to file), and the code of the release evaluates them.

\section{Validation}\label{sec:validation}
This section tests whether the two components can be relied on. For the scenarios it asks whether the simulated loss of Section~\ref{sec:scenarios} depends on our simulator settings, on the demand seed or on the step length. For the logged episodes it asks whether the records are complete, whether an episode can be simulated again from them, whether observations rebuilt from the logs equal those of the simulator, and what happened to every vehicle. The checks of the records were run on the tables that the logger wrote. The release was then compared with these tables column by column (Section~\ref{sec:format}). The scripts and outputs are part of the code release. Table~\ref{tab:checks} at the end of the section summarizes all checks.

\subsection{Scenarios: robustness of the simulated loss}\label{sec:scenval}
The loss of scheduled demand under the four generator settings is reported in Section~\ref{sec:scenarios} (Table~\ref{tab:generator}, Fig.~\ref{fig:loss}). Three checks test how far it depends on choices of ours.

\textbf{Settings of the released IZ code.} The simulations of Section~\ref{sec:scenarios} use the settings of this dataset, not those of the released IZ code, whose default configuration (not changed by its experiment scripts) runs 1{,}000\,s with a 25\,s warm-up, without teleporting, without a limit on the insertion delay, with collisions ignored and with IZ's own vehicle mix, buses included. To test whether the loss depends on our settings, we simulated a stratified sample of \duN{} intersections (up to 17 per city and phase group) with the released generator and the released IZ code's settings, once over its 1{,}000\,s and once over our 3\,h with the last 2\,h measured. Table~\ref{tab:upstream} compares the loss under the three combinations of settings and run length. A vehicle counts as lost if it was scheduled in the measured period and had not entered the network at its end. With the released code's settings over 3\,h the loss is larger than with ours (median \duTwoMed\,\% against \duRMed\,\%, larger at \duTwoHigher\,\% of the intersections), because no vehicle is removed from a jam. Over the 1{,}000\,s of the released code, which start from an empty network, queues have less time to grow: the median loss is \duOneMed\,\%, \duOneGtTen\,\% of the sampled intersections still lose more than a tenth, and the intersections rank as under our settings (Spearman correlation \duRho). The loss thus also occurs under the settings of the released code, and its size depends on the settings and on the length of the run. The sample holds more intersections with many phases than IZ, so its medians are higher than those over all intersections.

\begin{table}[H]\centering
\caption{\textbf{Released generator under the settings of the released IZ code and under the dataset's settings} (\duN{} intersections, stratified by city and phase group, demand seed 7701, fixed-time control). Dataset settings: the simulation of all intersections in Section~\ref{sec:scenarios}.}\label{tab:upstream}
\small\begin{tabular}{@{}lccc@{}}\toprule & IZ settings & IZ settings, 3\,h & dataset settings \\ \midrule
code & IZ release (912d102) & IZ release (912d102) & this dataset \\
vehicles & IZ mix incl.\ buses & IZ mix incl.\ buses & IZ mix, 4 bus lines \\
step & 0.5\,s & 0.5\,s & 0.5\,s \\
simulated & 1{,}000\,s & 3\,h & 3\,h \\
measured & after 25\,s & last 2\,h & last 2\,h \\
teleport & off & off & after 650\,s \\
insertion limit & none & none & 100\,s \\
collisions & ignored & ignored & teleported (default) \\
\midrule median loss (\%) & 19.7 & 59.8 & 49.3 \\
intersections losing $>$10\,\% (\%) & 62 & 82 & 81 \\
\bottomrule\end{tabular}

\end{table}

\textbf{Seeds, step length and determinism.} To measure the variation between demand realizations, every intersection with demand was simulated with two further demand seeds under the released generator and with capacity conditioning (\dnSeedRuns{} more runs). The lost share of an intersection varies little between the three seeds: the median standard deviation (SD) is \dnSeedSdMedR{} percentage points for the released generator and \dnSeedSdMedT{} with capacity conditioning (95th percentile \dnSeedSdQR{} and \dnSeedSdQT), and the medians of the three-seed means are \dnSeedMeanMedR\,\% and \dnSeedMeanMedT\,\%. The step-length and determinism checks use a stratified sample of \dvSampleN{} intersections from those that pass the filter of the selection (Section~\ref{sec:trajectories}, ten per city and phase group where available). The step length matters, as expected from the driver model (\emph{Simulation} in Section~\ref{sec:trajectories}). With a 1\,s step SUMO reports \dnCollNOne{} collisions at the sampled intersections (\dnCollOne{} per 100 scheduled vehicles) and teleports the vehicles involved, which frees capacity: the median loss is \dnNeverOne\,\%, against \dnNeverHalf\,\% at 0.5\,s. At 0.5\,s there are \dnCollNHalf{} collisions and at 0.25\,s none, with a median loss of \dnNeverQuarter\,\%. Generating the routes of the \dvHashN{} sampled intersections in a second process with another hash seed changed \dvHashDiffFour{} route files: the corrected generator is deterministic.

\subsection{Trajectories: the logged records}
\subsubsection{Integrity of the records}
\textbf{Files.} All \dvShaFiles{} files of the original logs were verified against their SHA-256 checksums (\dvShaFail{} mismatches). Every file of the release is listed with its SHA-256 checksum in \texttt{CHECKSUMS.sha256}, which the code of the release verifies after a download. The logs hold exactly \dsEpisodes{} episodes: 20 routes for each of 100 intersections and 17 controller arms, with five bus weights for each RL arm.

\textbf{Decision tables.} In all \dvEpisodes{} episodes the decision table has 1{,}800 rows, 4\,s apart, from 3{,}600\,s to 10{,}796\,s (\dvStepLenOK{} episodes pass). No executed action lies outside the logged feasible-action mask, no mask is empty and no action is missing (\dvActOutside{} violations in \dvStepsAll~million decisions). The stored reward stages are consistent with each other in every row: the scalar reward equals the sum of the components of the reward vector, each penalized objective equals the normalized objective minus the shared penalty, and the behaviour reward equals the dot product of the behaviour preference with the penalized objectives (largest absolute deviation \dvRewardErr, floating-point precision). No reward value reaches the clipping bounds (\dvClipped{} values).

\textbf{Crossing and vehicle tables.} No vehicle appears twice in a crossing table, every row is either completed or censored, and no delay is negative or exit earlier than entry (\dvDupVeh{} and \dvNegDelay{} violations in \dvCrossM~million crossings). In the vehicle tables (\dvVehRowsB~billion rows) distances lie between 0 and 250\,m and speeds and waiting times are non-negative in every episode, checked on the column statistics.

\textbf{Same demand for every controller.} For each of the \dvPairs{} pairs of intersection and route, all 17 arms record the same route-file hash (\dvPairsRouteOK{} pairs) and the same network hash (\dvPairsNetOK), so differences between controllers at a pair are not differences in demand.

\subsubsection{Replay}
To test that an episode can be regenerated from its stored configuration, we replayed a sample: at each of the 100 intersections one randomly chosen route, with fixed time, rule-based TSP, max pressure, MP-TSP ($\sigma=0.5$ and original) and one randomly chosen RL seed at its five weights (\dvRepChildren{} folders, \dvRepEpisodes{} episodes, \dvRepSites{} intersections). Each replay starts from the folder's stored configuration, regenerates the scenario from the intersection files and seeds, and writes new tables with the logging code of the frozen evaluation revision, on a different machine from the original collection. The regenerated network and route files have the archived hashes in \dvRepScenario{} cases, and in \dvRepIdentical{} of \dvRepEpisodes{} episodes all three tables are identical to the archived ones in every column and row (first columns of Table~\ref{tab:roundtrip}). The remaining episode is Los Angeles 827, RL seed 5613, route 6616, $w=0.7$. Its 1{,}800 actions are identical, but one vehicle that SUMO had discarded at the network boundary in the archived run (after waiting 100\,s for insertion) was inserted in the replay. The vehicle table has 17 more rows, and 18 decisions differ in the vehicle count, with a largest reward difference of 0.004. A tie at the insertion time limit is a possible explanation. We count the episode as not reproduced. This replay was run with the internal code that collected the data. A second, smaller test replayed 125 episodes from clean copies of the public repositories (Code availability).

\subsubsection{Reconstruction of the observation}\label{sec:roundtrip}
This check tests the central promise of the dataset, that observations can be computed from the logs. It compares features that were computed offline from the tables with the features that the simulator computed live, in the replayed episodes of the previous check. Table~\ref{tab:roundtrip} gives the result by controller. The learning view is built offline from the decision and vehicle tables. During each replay we also recorded the state that the simulation environment itself computes at every decision (the input a controller would receive live), and compared it with the state rebuilt from the \emph{archived} tables, feature by feature. Over \dvRtEpisodes{} episodes and \dvRtCellsM~million feature values, \dvRtDiff{} values differ by more than $10^{-6}$, all of them in the one episode whose replay is not identical. We then compared the live state with the released view arrays of the same episodes (\dvCacheEpisodes{} episodes: 500 of the RL policies, 100 each of max pressure, MP-TSP with $\sigma=0.5$ and the original MP-TSP, and the 42 fixed-time and 33 rule-based TSP episodes that the view keeps. The fixed-time and rule-based TSP episodes that the view excludes cannot be compared). The traffic features (all movement features, served densities, time since a phase was last served) and the actions agree except for \dvCacheDynOK{} values, all in the one episode that was not reproduced. For the RL episodes, whose green limits are those of the view, the timing features agree in every value (\dvCacheRLexact{} episodes identical in all features). Their masks differ at \dvMaskRLSteps{} of 900{,}000 decisions (0.41\,\%) in \dvMaskRLEpisodes{} of 500 episodes, or in 13{,}719 of 3{,}348{,}000 mask entries (\dvMaskRLShare\,\%), in every case because the view allows a phase that the logged mask did not (\dvMaskRLWider{} decisions): the view's mask applies the green limits but not the 300\,s maximum-red rule. No logged action is forbidden by the view's mask (\dvMaskActionMasked{} cases). For controllers logged under other limits the timing features and masks are re-expressed by construction (last column of Table~\ref{tab:roundtrip}).

\begin{table}[H]\centering
\caption{\textbf{Replay and reconstruction of the observation} by controller. Replay: archived episodes regenerated from their stored configuration. Identical: all three tables equal in every value. Rebuilt state: movement and phase features computed offline from the archived tables against the state recorded live in the replay. Learning view: the released arrays against the live state. Traffic features must agree, timing features are re-expressed under the view's green limits of 10 and 120\,s.}\label{tab:roundtrip}
\small\begin{tabular}{@{}lrrrrrr@{}}\toprule & \multicolumn{2}{c}{replay} & \multicolumn{2}{c}{rebuilt state vs live} & \multicolumn{2}{c}{learning view vs live}\\\cmidrule(lr){2-3}\cmidrule(lr){4-5}\cmidrule(l){6-7}controller & episodes & identical & cells (M) & differing & traffic cells differing & timing cells re-expressed (\%)\\ \midrule
per-site RL & 500 & 499 & 254.0 & 180 & 180 & 0.0 \\
fixed time & 100 & 100 & 50.8 & 0 & 0 & 19.1 \\
rule-based TSP & 100 & 100 & 50.8 & 0 & 0 & 19.8 \\
max pressure & 100 & 100 & 50.8 & 0 & 0 & 20.6 \\
MP-TSP, setpoints & 100 & 100 & 50.8 & 0 & 0 & 20.6 \\
MP-TSP, original & 100 & 100 & 50.8 & 0 & 0 & 20.5 \\
\midrule all & 1{,}000 & 999 & 508.0 & 180 & 180 & 8.7 \\
\bottomrule\end{tabular}

\end{table}

\subsubsection{Vehicle accounting}\label{sec:accounting}
This check follows every vehicle of an episode to its outcome, so that a user can tell how many vehicles a reported delay leaves out. Delays computed from completed crossings omit vehicles that never entered, were still in the region at the end or were teleported, so these must be counted. Three populations occur in this paper, and their percentages cannot be compared directly: (i) the vehicles scheduled in the window, on which the simulation of all IZ intersections reports the loss, (ii) all vehicles of the window, which also include those that were in the network or waiting for insertion when it opened, and (iii) the vehicles that entered the 250\,m region, on which the crossing table reports. A share of \dvDiscardMean\,\% that were never inserted and a share of \dvCompletedShare\,\% that completed their crossing can therefore both hold, because the first refers to population (ii) and the second to population (iii).

Table~\ref{tab:accounting} follows SUMO's own counts per episode over the 2\,h window, by controller and by phase group. Its cohort is every vehicle of the window: the vehicles scheduled in it and those that were already in the network or waiting for insertion when it opened (about \dvCarriedShare\,\% of the cohort, from the 1\,h run-up). Each of them ends the window in exactly one state: arrived, still in the network, or never inserted. \emph{Never inserted} is an outcome at the end of the window and combines two cases, which \texttt{episodes.parquet} stores separately: vehicles that SUMO discarded after they had waited 100\,s at the network boundary (\dvDiscardedOnly\,\% of the vehicles of the window over all episodes) and vehicles that were still waiting there when the window closed (\dvPendingOnly\,\%). The three shares add up to 100\,\% in every episode. Over all episodes \dvDiscardMean\,\% of the vehicles of the window were never inserted (median episode \dvDiscardMed\,\%, 90th percentile \dvDiscardNinety\,\%). The loss is concentrated at intersections with many phases, as expected from Section~\ref{sec:scenarios}.

Teleports are rare (\dvTelePerEp{} vehicles per episode on average, none in \dvTeleNoneShare\,\% of the episodes). A teleported vehicle is put back on its route and may still arrive, so teleports overlap with the three outcomes. Of the \dvCrossM~million vehicles that entered the 250\,m region, \dvCompletedShare\,\% completed their crossing in the window, \dvCensEndShare\,\% were still in the region when it closed and \dvCensTeleShare\,\% were teleported. The last two groups are flagged as censored in the crossing table, with their last observed position. Users who compare controllers should report these shares with the delays, because a controller that serves fewer vehicles can show a lower delay of the vehicles it served.

\begin{table}[H]\centering
\caption{\textbf{Vehicle accounting} from SUMO's counts, summed over the episodes of a group. Outcome: share of the vehicles of the 2\,h window (scheduled in it, or in the network or waiting for insertion when it opened) that arrived, were still in the network at its end, or were never inserted (discarded after waiting 100\,s at the network boundary, or still waiting there at the end). The three add up to 100\,\%. Teleported: vehicles teleported at least once, as a share of the same vehicles. They may also have arrived. Left region open: vehicles in the 250\,m region when the window closed, as a share of the vehicles that entered the region.}\label{tab:accounting}
\small\begin{tabular}{@{}lrrrrrr@{}}\toprule & & \multicolumn{3}{c}{outcome (\% of the vehicles of the window)} & \multicolumn{2}{c}{other shares (\%)} \\\cmidrule(lr){3-5}\cmidrule(lr){6-7} & episodes & arrived & in network at end & never inserted & teleported & left region open \\ \midrule
per-site RL & 30{,}000 & 93.9 & 2.8 & 3.3 & 0.02 & 1.7 \\
fixed time & 2{,}000 & 91.1 & 4.2 & 4.6 & 0.05 & 2.6 \\
rule-based TSP & 2{,}000 & 91.5 & 3.9 & 4.5 & 0.05 & 2.3 \\
max pressure & 2{,}000 & 91.8 & 3.1 & 5.1 & 0.06 & 1.8 \\
MP-TSP, setpoints & 20{,}000 & 91.2 & 3.3 & 5.5 & 0.07 & 2.0 \\
MP-TSP, original & 2{,}000 & 90.6 & 3.5 & 6.0 & 0.19 & 2.1 \\
\addlinespace 2--3 phases & 25{,}520 & 95.6 & 2.0 & 2.5 & 0.01 & 1.0 \\
4 phases & 16{,}820 & 90.6 & 4.0 & 5.5 & 0.07 & 2.3 \\
5--6 phases & 15{,}660 & 90.4 & 3.7 & 5.9 & 0.08 & 2.7 \\
\midrule all & 58{,}000 & 92.6 & 3.1 & 4.3 & 0.05 & 1.9 \\
\bottomrule\end{tabular}

\end{table}

\subsubsection{Coverage of behaviour}\label{sec:coverage}
A learner can only learn from decisions that the data contain. This check therefore asks three questions: how many different trajectories the logged controllers produced, at how many decisions a controller had a choice at all, and how the maximum-red rule limited these choices.

\emph{Different trajectories.} The logged controllers are not all distinct: at a given intersection and route the 29 logged controller configurations produce a median of \dvDistinctMed{} different action sequences, and the ten MP-TSP setpoints a median of \dvDistinctSetpoints, because the setpoint stops changing the decisions once the bus term dominates. In total the archive holds \dvDistinctSeq{} distinct action sequences.

\emph{Decisions with a choice.} Distinct sequences show that the trajectories differ. They do not show which decisions the data cover. Table~\ref{tab:coverage} therefore counts, for each controller and phase group, the decisions at which more than one phase was feasible, and how the controller chose there. In \dcFreeAll\,\% of all decisions more than one phase was feasible: \dcFreeRL\,\% for the RL policies, which may hold a phase for up to 120\,s, and \dcFreeMP\,\% for max pressure and the setpoints, whose 20/50\,s limits leave fewer choices. At these decisions the RL policies switched in \dcSwitchRL\,\% and the max-pressure family in \dcSwitchMP\,\% of the cases (Table~\ref{tab:coverage} separates decisions with and without a bus in the region), and every controller spread its choices over the phases (entropy of the chosen phase 0.84 to 0.94 of its maximum). For fixed time and rule-based TSP these shares count decisions at which the logged mask marks more than one phase, not choices: outside a transition their mask marks every phase, while the program decides the sequence. The share of decisions with a choice varies between intersections more than between phase groups. The data thus contain the behaviour of these 29 controller configurations, with many deliberate choices. They do not support the evaluation of an arbitrary policy, which may choose actions in states that none of them visited (Section~\ref{sec:limitations}).

\emph{Maximum red.} The RL policies, max pressure and the setpoints force a phase that has been red for 300\,s at the next decision with a choice. The switch then passes through the clearance stages, so a forced phase can stay red somewhat longer than 300\,s (longest red in their episodes \dmrEnforcedMax\,s). Fixed time and rule-based TSP never reach this limit (\dmrFT{} and \dmrTSP\,s). The original MP-TSP has no maximum-red rule: in \dmrOrigEp{} of its 2{,}000 episodes (\dmrOrigEpShare\,\%) a phase stays red for more than 300\,s, up to the whole window (\dmrOrigMax\,s).

\begin{table}[H]\centering
\caption{\textbf{Decisions with a choice} (more than one feasible phase) per controller and phase group: share of all decisions, pooled (10th--90th percentile over intersections). Switches at these decisions with and without a bus in the 250\,m region. Entropy of the chosen phase at these decisions relative to its maximum $\log_2$(phases), median over intersections. Fixed time and rule-based TSP follow their program. Outside a transition their logged mask marks every phase, so their rows count decisions with several phases marked, not choices.}\label{tab:coverage}
\small\begin{tabular}{@{}lrrrrr@{}}\toprule & & decisions with & \multicolumn{2}{c}{switch at a choice (\%)} & entropy of \\\cmidrule(lr){4-5} & episodes & a choice (\%) & bus in region & no bus & chosen phase \\ \midrule
per-site RL & 30{,}000 & 59 (47--69) & 20 & 24 & 0.88 \\
fixed time & 2{,}000 & 82 (70--90) & 21 & 25 & 0.92 \\
rule-based TSP & 2{,}000 & 84 (76--90) & 19 & 24 & 0.94 \\
max pressure & 2{,}000 & 24 (16--41) & 67 & 52 & 0.84 \\
MP-TSP, setpoints & 20{,}000 & 24 (17--40) & 61 & 54 & 0.85 \\
MP-TSP, original & 2{,}000 & 26 (19--43) & 54 & 55 & 0.87 \\
\addlinespace 2--3 phases & 25{,}520 & 47 (40--57) & 31 & 30 & 0.88 \\
4 phases & 16{,}820 & 47 (39--55) & 28 & 30 & 0.83 \\
5--6 phases & 15{,}660 & 44 (39--49) & 29 & 34 & 0.87 \\
\midrule all & 58{,}000 & 46 (39--55) & 29 & 31 & 0.86 \\
\bottomrule\end{tabular}

\end{table}

\subsubsection{Performance of the logged controllers}\label{sec:performance}
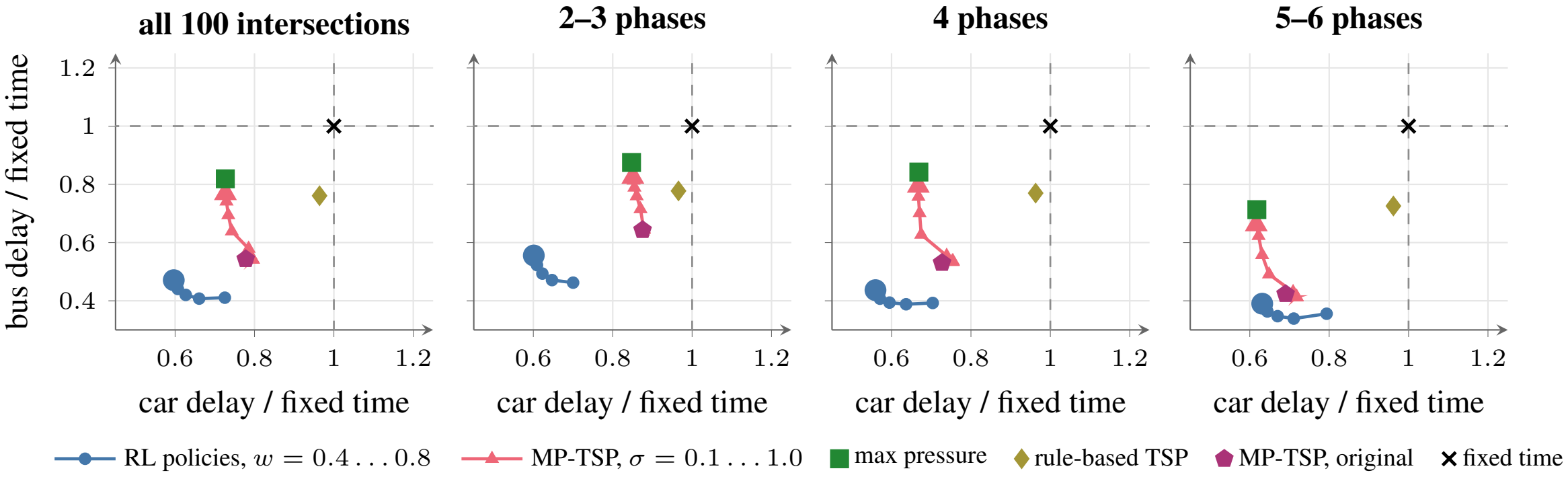
\begin{figure}[H]\centering\begin{tikzpicture}\begin{groupplot}[group style={group name=gfr, group size=4 by 1, horizontal sep=4mm, y descriptions at=edge left}, ds3, width=0.285\linewidth, height=4.3cm, xmin=0.45, xmax=1.25, ymin=0.3, ymax=1.25, xlabel={car delay / fixed time}, ylabel={bus delay / fixed time}]\nextgroupplot[title={all 100 intersections}, legend to name=legFront, legend columns=6, legend style={/tikz/every even column/.append style={column sep=6pt}}]\addplot[black!45, dashed, line width=0.5pt, forget plot] coordinates {(1,0) (1,3)};\addplot[black!45, dashed, line width=0.5pt, forget plot] coordinates {(0,1) (3,1)};\addplot[dsBlue, mark=*, mark size=1.3pt] coordinates {(0.5966,0.4709) (0.6069,0.4407) (0.6268,0.4203) (0.6606,0.4075) (0.7253,0.4107)};\addlegendentry{RL policies, $w=0.4\ldots0.8$}\addplot[dsBlue, only marks, mark=*, mark size=2.6pt, forget plot] coordinates {(0.5966,0.4709)};\addplot[dsRed, mark=triangle*, mark size=1.4pt] coordinates {(0.7268,0.7686) (0.7294,0.7415) (0.734,0.6944) (0.7429,0.6388) (0.7852,0.5791) (0.7955,0.5422) (0.7953,0.5418) (0.7957,0.5423) (0.7956,0.5417) (0.7957,0.5417)};\addlegendentry{MP-TSP, $\sigma=0.1\ldots1.0$}\addplot[dsRed, only marks, mark=triangle*, mark size=2.8pt, forget plot] coordinates {(0.7268,0.7686)};\addplot[dsGreen, only marks, mark=square*, mark size=2.2pt] coordinates {(0.7265,0.819)};\addlegendentry{max pressure}\addplot[dsYellow!80!black, only marks, mark=diamond*, mark size=2.2pt] coordinates {(0.9639,0.7609)};\addlegendentry{rule-based TSP}\addplot[dsPurple, only marks, mark=pentagon*, mark size=2.2pt] coordinates {(0.7779,0.5433)};\addlegendentry{MP-TSP, original}\addplot[black, only marks, mark=x, mark size=2.6pt, line width=0.9pt] coordinates {(1,1)};\addlegendentry{fixed time}\nextgroupplot[title={2--3 phases}]\addplot[black!45, dashed, line width=0.5pt, forget plot] coordinates {(1,0) (1,3)};\addplot[black!45, dashed, line width=0.5pt, forget plot] coordinates {(0,1) (3,1)};\addplot[dsBlue, mark=*, mark size=1.3pt] coordinates {(0.6012,0.5556) (0.6092,0.5226) (0.6228,0.4934) (0.6471,0.4712) (0.7002,0.4623)};\addplot[dsBlue, only marks, mark=*, mark size=2.6pt, forget plot] coordinates {(0.6012,0.5556)};\addplot[dsRed, mark=triangle*, mark size=1.4pt] coordinates {(0.8507,0.8249) (0.8525,0.8133) (0.8547,0.7893) (0.8604,0.7594) (0.87,0.7151) (0.878,0.646) (0.8781,0.6453) (0.8783,0.6452) (0.8784,0.6451) (0.8783,0.6453)};\addplot[dsRed, only marks, mark=triangle*, mark size=2.8pt, forget plot] coordinates {(0.8507,0.8249)};\addplot[dsGreen, only marks, mark=square*, mark size=2.2pt] coordinates {(0.8474,0.8752)};\addplot[dsYellow!80!black, only marks, mark=diamond*, mark size=2.2pt] coordinates {(0.9657,0.7774)};\addplot[dsPurple, only marks, mark=pentagon*, mark size=2.2pt] coordinates {(0.8752,0.6432)};\addplot[black, only marks, mark=x, mark size=2.6pt, line width=0.9pt] coordinates {(1,1)};\nextgroupplot[title={4 phases}]\addplot[black!45, dashed, line width=0.5pt, forget plot] coordinates {(1,0) (1,3)};\addplot[black!45, dashed, line width=0.5pt, forget plot] coordinates {(0,1) (3,1)};\addplot[dsBlue, mark=*, mark size=1.3pt] coordinates {(0.5595,0.4366) (0.5708,0.4072) (0.5948,0.3938) (0.6366,0.3881) (0.7037,0.3926)};\addplot[dsBlue, only marks, mark=*, mark size=2.6pt, forget plot] coordinates {(0.5595,0.4366)};\addplot[dsRed, mark=triangle*, mark size=1.4pt] coordinates {(0.6674,0.7941) (0.6677,0.7576) (0.6706,0.7012) (0.6748,0.6275) (0.7388,0.5548) (0.7537,0.5353) (0.7525,0.5344) (0.7545,0.5363) (0.7542,0.5348) (0.7539,0.5338)};\addplot[dsRed, only marks, mark=triangle*, mark size=2.8pt, forget plot] coordinates {(0.6674,0.7941)};\addplot[dsGreen, only marks, mark=square*, mark size=2.2pt] coordinates {(0.6688,0.8423)};\addplot[dsYellow!80!black, only marks, mark=diamond*, mark size=2.2pt] coordinates {(0.963,0.7699)};\addplot[dsPurple, only marks, mark=pentagon*, mark size=2.2pt] coordinates {(0.7271,0.5304)};\addplot[black, only marks, mark=x, mark size=2.6pt, line width=0.9pt] coordinates {(1,1)};\nextgroupplot[title={5--6 phases}]\addplot[black!45, dashed, line width=0.5pt, forget plot] coordinates {(1,0) (1,3)};\addplot[black!45, dashed, line width=0.5pt, forget plot] coordinates {(0,1) (3,1)};\addplot[dsBlue, mark=*, mark size=1.3pt] coordinates {(0.6313,0.3901) (0.6444,0.3633) (0.6701,0.3472) (0.7108,0.3389) (0.7936,0.3556)};\addplot[dsBlue, only marks, mark=*, mark size=2.6pt, forget plot] coordinates {(0.6313,0.3901)};\addplot[dsRed, mark=triangle*, mark size=1.4pt] coordinates {(0.6163,0.6615) (0.6222,0.6231) (0.6311,0.5577) (0.6485,0.4911) (0.7091,0.4302) (0.7178,0.4132) (0.7183,0.4134) (0.7173,0.4134) (0.7171,0.413) (0.7177,0.4137)};\addplot[dsRed, only marks, mark=triangle*, mark size=2.8pt, forget plot] coordinates {(0.6163,0.6615)};\addplot[dsGreen, only marks, mark=square*, mark size=2.2pt] coordinates {(0.6178,0.7131)};\addplot[dsYellow!80!black, only marks, mark=diamond*, mark size=2.2pt] coordinates {(0.9618,0.7257)};\addplot[dsPurple, only marks, mark=pentagon*, mark size=2.2pt] coordinates {(0.6902,0.4233)};\addplot[black, only marks, mark=x, mark size=2.6pt, line width=0.9pt] coordinates {(1,1)};\end{groupplot}\node[anchor=north, font=\scriptsize] at ([yshift=-9mm]$(gfr c1r1.south west)!0.5!(gfr c4r1.south east)$) {\pgfplotslegendfromname{legFront}};\end{tikzpicture}
\caption{\textbf{Car and bus delay of the logged controllers relative to fixed time} (fixed time at 1, 1: ratio of the mean delay of the completed crossings of an episode to that of fixed time on the same route, geometric mean over the 20 routes, and seeds, of an intersection and then over the intersections). The controllers use different green limits (Table~\ref{tab:controllers}), so the positions compare controller configurations, not algorithms alone. The differences combine the phase-selection policy with the clearance timing of each controller (yellow in Table~\ref{tab:controllers}). Blue: per-site RL policies at the five bus weights (mean of three seeds, $w=0.4$ marked). Red: MP-TSP at its ten setpoints ($\sigma=0.1$ marked). Lines connect the configurations in parameter order. They show the observed trade-offs between mean car and bus delay, not Pareto-optimal sets. Single marks: the other classical controllers. Panels: all 100 intersections and the three phase groups.}
\label{fig:behaviour}\end{figure}

The value of logged data depends on how well and how differently the logged controllers performed. This subsection therefore reports their delays. Fig.~\ref{fig:behaviour} places every controller by its car delay and its bus delay relative to fixed time, for all intersections and for the three phase groups. The delay of a vehicle is the time it spent in the 250\,m region minus the free-flow time $250/v_{\max}$ of its entry lane (at least 0), and the delay of an episode is the mean over its completed crossings. The tables and figures of this paper use this delay, not SUMO's time loss. The delay of an episode is divided by that of fixed time on the same route, and these ratios are averaged with the geometric mean, which treats a halving and a doubling alike, first over the routes (and seeds) of an intersection and then over the intersections. The logged controllers span the trade-off between the two delays. Relative to fixed time on the same route, the median over the intersections of the RL policies' car delay ratio is \dvRLcarMed{} and that of their bus delay ratio \dvRLbusMed, and their five bus weights trace a trade-off curve from lower car delay to lower bus delay. The ten MP-TSP setpoints trace a second curve, and max pressure and rule-based TSP lie apart from both, so the records contain good and poor decisions for either objective. Per intersection, fixed-time car delay ranges from \dvFTcarLo{} to \dvFTcarHi\,s per vehicle (median \dvFTcarMed\,s).

\emph{Clearance times.} The comparison with fixed time contains more than control. Fixed time and rule-based TSP keep the yellow of the program, which is longer than 3\,s at 38 of the 100 intersections, whereas the RL policies switch with 3\,s of yellow and max pressure and MP-TSP with an effective 2.5\,s (Table~\ref{tab:controllers}). To measure how much of a gain against fixed time comes from the interface and its shorter clearance, we ran the fixed-time program through the same phase-selection interface that the other controllers use, with 3\,s of yellow, the 4\,s decision grid and the same green shares and cycle. FT-I changes the yellow and the decision grid together, so it measures their joint effect. We call this controller fixed time through the interface (FT-I). The runs use ten routes outside the logs (9301--9310) at the 100 intersections and are not among the logged episodes. FT-I alone has a lower car delay than the program (Table~\ref{tab:clearance}). Against FT-I the car-delay gains of max pressure and of the RL policies are 7 to 9 percentage points smaller than against fixed time, but remain large. Comparisons among the controllers that select phases share the interface but not every setting: the RL policies use 3\,s of yellow, green limits of 10 and 120\,s and the maximum-red rule, max pressure and MP-TSP use an effective 2.5\,s of yellow and limits of 20 and 50\,s, and the original MP-TSP has no maximum-red rule (Table~\ref{tab:controllers}). A comparison between two of these arms is therefore a comparison of controllers with their configurations.

\begin{table}[H]\centering
\caption{\textbf{Gains against fixed time and against fixed time through the interface (FT-I).} Change in delay, \% [95\,\% interval of a paired bootstrap over intersections], geometric mean over the 100 intersections on routes 9301--9310, bus weight 0.5. RL policy: of the three training seeds of each intersection, the one with the lowest mean score over the five bus weights on the tuning routes 6636--6640, which are disjoint from the routes of this table.}\label{tab:clearance}
\footnotesize\setlength{\tabcolsep}{3pt}\begin{tabular}{@{}lcccc@{}}\toprule
 & \multicolumn{2}{c}{car delay against} & \multicolumn{2}{c}{bus delay against} \\
controller & fixed time & FT-I & fixed time & FT-I \\ \midrule
FT-I & \ftiVsFTCar & & \ftiVsFTBus & \\
max pressure & \ftnMaxPCar & \ftiMaxPCar & \ftnMaxPBus & \ftiMaxPBus \\
RL policy & \ftnTeachCar & \ftiTeachCar & \ftnTeachBus & \ftiTeachBus \\
\bottomrule\end{tabular}
\end{table}

\subsubsection{Green limits of the released view}
The released view uses green limits of 10 and 120\,s. Episodes logged under tighter limits remain valid under wider ones, not the reverse: when the timing state and the mask are recomputed for other limits, all episodes of max pressure and MP-TSP (logged at 20/50\,s) fit the view, whereas none of the RL episodes would fit limits of 20/50\,s (Table~\ref{tab:envelopes}). The \dvViewExcluded{} fixed-time and rule-based TSP episodes with greens below 10\,s are the only ones the view leaves out (\dvSupFT\,\% and \dvSupTSP\,\% of these arms fit).

\begin{table}[H]\centering
\caption{\textbf{Episodes whose logged actions are all feasible under other green limits} (\%), when the timing state and mask are recomputed. Sample: routes 6611, 6615, 6619, 6623 and 6627 of every intersection and arm (\dvEnvEpisodes{} episodes).}\label{tab:envelopes}
\small\begin{tabular}{@{}lrrrrr@{}}\toprule & \multicolumn{5}{c}{minimum / maximum green (s)}\\\cmidrule(l){2-6}
logged controller (own limits) & 5/120 & 10/120 & 10/60 & 15/90 & 20/50 \\ \midrule
per-site RL (10/120) & 100 & 100 & 6 & 0 & 0 \\
fixed time (program) & 95 & 42 & 40 & 20 & 5 \\
rule-based TSP (program) & 95 & 33 & 23 & 19 & 1 \\
max pressure (20/50) & 100 & 100 & 100 & 100 & 100 \\
MP-TSP, setpoints (20/50) & 100 & 100 & 100 & 100 & 100 \\
MP-TSP, original (20/50) & 100 & 100 & 100 & 100 & 100 \\
\bottomrule\end{tabular}

\end{table}

\subsubsection{The released format against the logs}\label{sec:format}
The release stores the logs in a compact form (Section~\ref{sec:structure}), so we tested that nothing is lost beyond the resolutions to which the release rounds each column (Table~\ref{tab:fields}). (i) Every column of the logger's three tables was reconstructed from the release for all \dsEpisodes{} episodes and compared with the logs. Columns stored without loss agree exactly or to floating-point rounding, and the rounded ones agree within half of their resolution. (ii) The logged reward, recomputed from the vehicle table and the constants of each episode, agrees with the logged values to \dqRewardMaxDev{} in every stage. This covers all 1{,}800 decisions of every episode. For the last decision the computation starts from the three stored inputs (Section~\ref{sec:structure}), so there the check confirms the computation and not the inputs. (iii) The reconstruction of the observation (Section~\ref{sec:roundtrip}) was repeated with the state rebuilt from the release: over \dqRtValuesM~million feature values of the \dqRtEpisodes{} replayed episodes, \dqRtDiff{} differ by more than $10^{-6}$, all of them in the one episode whose replay is not identical. (iv) The learning view built from the release agrees with the view that was built from the original logs in every mask and action and to \dqViewMaxDev{} in every feature and reward (\dqViewEpisodes{} episodes). (v) The scenario code of the release regenerated the network and route files, including the bus routes and their timetable, with the recorded hashes for \dqScenPairs{} of \dqScenPairs{} randomly chosen pairs of intersection and route. (vi) The released policies, loaded with the code of the release, reproduce \dqPolicyOK{} of \dqPolicyN{} logged actions on one route of every intersection, seed and weight. The other 56 are near-ties in single precision. This check is separate from the two replays, in which all actions were identical.

\subsection{Summary}
Table~\ref{tab:checks} lists every check of this section with its scope and its result, in three groups: the scenarios, the logged episodes and the released format.

\begin{table}[H]\centering
\caption{\textbf{Summary of the validation checks}, grouped by what they validate.}\label{tab:checks}
\small\begin{tabular}{@{}L{4.6cm}L{5.3cm}L{5.6cm}@{}}\toprule
check & scope & result \\ \midrule
\multicolumn{3}{@{}l}{\emph{Scenarios (simulation of IntersectionZoo intersections)}} \\
Generator settings, simulated & \dzN{} intersections $\times$ 4 settings & median loss \dzNeverMedRAll\,\% (released), \dzNeverMedTAll\,\% (conditioned, re-timed) \\
Released IZ settings & \duN{} intersections & median loss \duOneMed\,\% (1{,}000\,s), \duTwoMed\,\% (3\,h) \\
Seed variation & \dzNstat{} intersections, 3 demand seeds, 2 settings & median SD \dnSeedSdMedR{} and \dnSeedSdMedT{} points \\
Step length & \dnStepN{} intersections, 1, 0.5 and 0.25\,s & collisions per 100 vehicles: \dnCollOne, \dnCollHalf, 0 \\
Route generation deterministic & \dvHashN{} intersections, two hash seeds & \dvHashDiffFour{} route files differ \\ \midrule
\multicolumn{3}{@{}l}{\emph{Logged episodes (original logs)}} \\
Checksums of the original logs & \dvShaFiles{} files & \dvShaFail{} mismatches \\
Decision-table invariants & \dvEpisodes{} episodes, \dvStepsAll\,M decisions & \dvActOutside{} violations, reward identities to \dvRewardErr{} \\
Crossing-table invariants & \dvCrossM\,M crossings & \dvDupVeh{} duplicates, \dvNegDelay{} negative delays \\
Same demand across controllers & \dvPairs{} intersection--route pairs & \dvPairsRouteOK{} with one route hash \\
Replay from stored configuration & \dvRepEpisodes{} episodes, \dvRepSites{} intersections & \dvRepIdentical{} identical in all tables \\
Rebuilt state against live state & \dvRtCellsM\,M feature values & \dvRtDiff{} differ \\
View arrays against live state & \dvCacheEpisodes{} episodes & traffic features: \dvCacheDynOK{} values differ \\
View mask against logged mask & 500 replayed RL episodes; second mask: 100 episodes, 180{,}000 decisions & first view mask (no maximum-red rule) wider at \dvMaskRLSteps{} decisions, no logged action forbidden. Second mask equal to the logged mask \\
Vehicle accounting & \dvEpisodes{} episodes & outcomes add up to 100\,\%, \dvDiscardMean\,\% never inserted \\
Maximum red & \dvEpisodes{} episodes & \dmrEnforcedMax\,s where enforced, original MP-TSP up to \dmrOrigMax\,s \\
Other green limits & \dvEnvEpisodes{} episodes, 5 pairs of limits & Table~\ref{tab:envelopes} \\ \midrule
\multicolumn{3}{@{}l}{\emph{Released format and public code}} \\
Release against the logs & \dsEpisodes{} episodes, every column & exact or within the resolution of Table~\ref{tab:fields} \\
Logged reward recomputed & \dsEpisodes{} episodes & agrees to \dqRewardMaxDev \\
Released policies & \dqPolicyN{} logged actions & \dqPolicyOK{} reproduced \\
Replay from the public code & 125 episodes, 25 intersections & 125 identical within the resolutions \\
\bottomrule\end{tabular}
\end{table}

\section{Usage}\label{sec:usage}
\textbf{Loading.} The code of the release is a small Python package that needs only numpy, pandas and pyarrow. It loads the tables by intersection, arm, route or episode with the columns that are asked for, computes the derived quantities and the logged reward, builds the learning view and verifies the checksums. On a desktop computer with a 12-core processor (AMD Ryzen 9 7900X) and the data on a solid-state drive, each table of one episode loads in at most \dqLoadEpisode\,s and all 580 episodes of an intersection in about \dqLoadSite\,s. Building the learning view for the whole dataset takes about two hours on eight cores of this computer.

\textbf{Splits.} Table~\ref{tab:splits} lists the routes and the groupings of the intersections that the release defines, with the use we made of each. The logged episodes use 20 routes. Three further blocks of routes are reserved for simulation, so that models can be selected, tuned and tested on demand that is not in the logs. The release also assigns the 100 intersections to five folds, balanced by phase group (\dsFolds{} intersections). They serve the question whether a controller works at an intersection it has never seen: train on the logs of four folds and evaluate at the intersections of the fifth, so that over the five rotations every intersection is once a test intersection that was absent from training. A held-out intersection is an unseen controlled intersection, not an unseen region: every fold contains intersections of several cities. For a test on unseen cities the intersections can be grouped by city instead (last row of Table~\ref{tab:splits}). Whether the networks of two intersections share streets cannot be checked from the files. They carry no geographic coordinates and place the neighbouring signals schematically, and the neighbour signals mostly use generic programs (\dnbSignals{} neighbour signals with \dnbPrograms{} distinct programs, \dnbTopShare\,\% of them the same one). No neighbour signal has the program of another intersection's controlled signal (\dnbLinks{} matches in any city). Using the released folds keeps results comparable between studies. Evaluation requires simulation: the scenario package regenerates any route of any intersection from its seeds, and the stored configurations give every simulator setting.

\begin{table}[H]\centering
\caption{\textbf{Routes and groupings of the intersections, their use in our studies and what a later user should know.}}\label{tab:splits}
\small\begin{tabular}{@{}L{3.1cm}L{4.2cm}L{8.2cm}@{}}\toprule
routes or grouping & use & note \\ \midrule
routes 6611--6630 & logged episodes & The learning view flags \drViewValShare\,\% of the intersection--route pairs as validation (\texttt{view\_splits.parquet}). The view does not drop the flagged pairs. It stores the flag with every episode, so the learner decides how to use it. \\
routes 6631--6635 & model selection in simulation & Not in the logs. To be simulated with the configuration templates and these seeds. The loss screen of the selection used route 6631 (step~2 in Section~\ref{sec:trajectories}). \\
routes 6636--6640 & tuning of classical setpoints and inference settings in simulation & Not in the logs. The selection of the 100 intersections also used these routes (step~4 in Section~\ref{sec:trajectories}), so they are not independent of the set. \\
routes 9301--9310 & final test in simulation & Not in the logs. To be simulated only once per study, with the configuration template of the controller arm and the seeds in \texttt{scenarios/splits.csv}. \\
five folds of intersections & transfer to an unseen intersection within the 100 & All records of a held-out intersection stay together. Shared streets between intersections cannot be ruled out from the source files. \\
five folds of cities & transfer to unseen cities & Two cities per fold: Atlanta and New York City, Boston and San Francisco, Chicago and Salt Lake City, Dallas and Seattle, Houston and Los Angeles (17 to 22 intersections per fold). The city of every intersection is in \texttt{sites.parquet}. \\
\bottomrule\end{tabular}
\end{table}

\textbf{Reporting.} We recommend four practices for reporting results on these scenarios, so that results of different studies can be compared. (i) Report delays relative to fixed time or another controller on the same routes, per intersection, and aggregate over intersections with their spread. (ii) Keep in mind that fixed time and the controllers that select phases differ in their clearance times, so that part of any gain against fixed time comes from the interface, its decision grid and its shorter yellow (Section~\ref{sec:performance}). Comparisons among the phase-selecting controllers are the cleaner ones. (iii) Report the served vehicles and the vehicles whose crossing was not completed together with the delays, as Table~\ref{tab:accounting} does for the logged controllers next to the delays of Fig.~\ref{fig:behaviour}. (iv) Name the population behind every percentage (Section~\ref{sec:accounting}).

Table~\ref{tab:worked} gives a template for practices (iii) and (iv) at one intersection and route. It has one block for each population: all vehicles of the window, and the cars and buses that entered the 250\,m region. Max pressure has the lower delay there and also serves more vehicles: it completes \weMoreCars{} more car crossings than fixed time, and fewer vehicles are never inserted (\weNeverMP\,\% against \weNeverFT\,\% of the vehicles of the window). A lower delay together with fewer served vehicles would instead be a warning that the controller serves a different subset of the traffic.

\begin{table}[H]\centering
\caption{\textbf{Worked accounting example:} \weSite, route \weRoute. Bold: the better value. The vehicles of the window are the \weScheduled{} scheduled in it and \weCarried{} that were in the network or waiting when it opened. The delays cover the completed crossings only. The intersection is the one whose never-inserted share under fixed time on this route is closest to the 90th percentile of the 100 intersections.}\label{tab:worked}
\small\begin{tabular}{@{}lrr@{}}\toprule & fixed time & max pressure \\ \midrule
\emph{All vehicles of the 2\,h window} (counters in \texttt{episodes.parquet}) & & \\
vehicles & 5{,}534 & 5{,}534 \\
\quad arrived & 4{,}752 & \textbf{4{,}890} \\
\quad still in the network at the end & 129 & 100 \\
\quad never inserted & 653 & \textbf{544} \\
\addlinespace\emph{Cars that entered the 250\,m region} (crossing table) & & \\
cars & 4{,}793 & 4{,}902 \\
\quad crossing completed & 4{,}688 & \textbf{4{,}845} \\
\quad crossing not completed & 105 & \textbf{57} \\
mean delay of the completed crossings (s) & 91.9 & \textbf{56.1} \\
\addlinespace\emph{Buses that entered the 250\,m region} (crossing table) & & \\
buses & 64 & 64 \\
\quad crossing completed & 64 & 64 \\
mean delay of the completed crossings (s) & 70.3 & \textbf{50.2} \\
\bottomrule\end{tabular}

\end{table}

\textbf{Learning from the data.} To illustrate the use of the dataset, we trained three standard offline learners on it. (i) Behaviour cloning imitates the logged actions with a masked cross-entropy loss. (ii) A double DQN is trained on the logs exactly as it would be trained online. It has no protection against the main problem of offline RL: the logs contain no outcome for actions that the logged controllers did not take, so a learner can overestimate their value. (iii) Conservative Q-learning (CQL)~\cite{kumar2020conservative} adds this protection by lowering the value of actions that are not in the data. Each learner is a multilayer perceptron with two hidden layers that is trained for one intersection on the observation of the logged RL policies. The DQN and CQL use the logged reward scalarized at bus weight 0.5. Behaviour cloning learns from all 1{,}800 decisions of an episode, the DQN and CQL from the 1{,}799 decisions that have a next decision. Every model was trained for a fixed 50{,}000 updates. One model was trained per intersection at \usSites{} intersections that were drawn at random before training (8, 6 and 6 from the three phase groups, seed 20261202), on three subsets of the episodes (all, the RL episodes only, the classical episodes only) and with two seeds, and then controlled its intersection in simulation on the five routes 6631--6635, which are not in the logs. The weight of the CQL penalty (0.1 or 1.0) was chosen per subset by simulation on two logged routes (6629 and 6630), with models trained on the other 18 routes. The final models were then trained on all 20 logged routes. In this example, routes 6631--6635 were used only to evaluate the trained models. Route 6631 had also been used to screen intersections during the construction of the dataset. Table~\ref{tab:usage} gives the delays and the served cars of every learner and subset against fixed time, with the RL policies and two classical controllers as references. The code is part of the dataset repository.

Three observations follow. (i) The composition of the data matters. Each learner had its lowest estimated car and bus delays when trained on the RL episodes only (CQL: \usCQLRlCar{} car and \usCQLRlBus{} bus delay against fixed time), which is close to the RL policies that produced them (\usRLCar{} and \usRLBus). Adding the classical episodes costs every learner car delay, and the classical episodes alone give the weakest models. (ii) Delay and served vehicles should be read together. On the classical episodes alone, the estimated car delay of the DQN against fixed time is \usDQNClassicalCar{} (95\,\% interval \usDQNClassicalCarInt) and that of CQL is \usCQLClassicalCar{} (\usCQLClassicalCarInt). Both intervals include zero, and each compares a learner with fixed time, not the two learners with each other. The DQN, however, serves 16.2\,\% fewer cars than fixed time (95\,\% interval $-29.8$ to $-3.9$\,\%), whereas for CQL the estimate is $-0.1$\,\% ($-2.5$ to $+2.2$\,\%), with no clear difference from fixed time. (iii) A run-time bus weight is harder to learn from these logs than a single trade-off. With the bus weight as an additional input (for behaviour cloning the weight that the logged controller acted for, for CQL a weight drawn for every transition that also scalarizes the reward), behaviour cloning follows the weight (bus delay from \usMoBCBusLo{} at $w=0.4$ to \usMoBCBusHi{} at $w=0.8$), but CQL gives almost the same result at every weight, and neither reaches the RL policies. These runs are a usage example with small standard models, not a benchmark of methods.

\begin{table}[H]\centering
\caption{\textbf{Standard offline learners trained on subsets of the data.} Delay and cars served against fixed time, \% [95\,\% interval of a paired bootstrap over intersections], at $w=0.5$: geometric mean over \usSites{} intersections, routes 6631--6635 (outside the logs), two training seeds. Bold: interval excludes zero.}\label{tab:usage}
\small\begin{tabular}{@{}llccc@{}}\toprule learner & trained on & car delay & bus delay & cars served \\ \midrule
behaviour cloning & all episodes & $-22$ [$-42, +3$] & {\bfseries\boldmath $-33$ [$-48, -14$]} & $-0.6$ [$-3.4, +2.3$] \\
 & RL episodes & {\bfseries\boldmath $-30$ [$-47, -8$]} & {\bfseries\boldmath $-45$ [$-57, -30$]} & $+1.9$ [$-0.7, +4.5$] \\
 & classical episodes & $-8$ [$-28, +16$] & {\bfseries\boldmath $-21$ [$-37, -2$]} & $-2.7$ [$-5.7, +0.2$] \\
\addlinespace
offline DQN & all episodes & {\bfseries\boldmath $-32$ [$-49, -14$]} & {\bfseries\boldmath $-47$ [$-57, -37$]} & {\bfseries\boldmath $+2.6$ [$+0.2, +5.2$]} \\
 & RL episodes & {\bfseries\boldmath $-38$ [$-54, -20$]} & {\bfseries\boldmath $-54$ [$-63, -42$]} & $+2.7$ [$-0.6, +5.8$] \\
 & classical episodes & $+31$ [$-8, +87$] & $+11$ [$-11, +39$] & {\bfseries\boldmath $-16.2$ [$-29.8, -3.9$]} \\
\addlinespace
CQL & all episodes & {\bfseries\boldmath $-38$ [$-52, -22$]} & {\bfseries\boldmath $-53$ [$-62, -42$]} & {\bfseries\boldmath $+3.8$ [$+1.8, +6.1$]} \\
 & RL episodes & {\bfseries\boldmath $-45$ [$-57, -32$]} & {\bfseries\boldmath $-58$ [$-66, -48$]} & {\bfseries\boldmath $+4.7$ [$+2.7, +7.2$]} \\
 & classical episodes & $-24$ [$-44, +1$] & {\bfseries\boldmath $-43$ [$-55, -30$]} & $-0.1$ [$-2.5, +2.2$] \\
\addlinespace
RL policy of the intersection & (reference) & {\bfseries\boldmath $-48$ [$-61, -33$]} & {\bfseries\boldmath $-60$ [$-68, -50$]} & {\bfseries\boldmath $+4.3$ [$+2.2, +6.8$]} \\
max pressure & (reference) & {\bfseries\boldmath $-42$ [$-56, -23$]} & {\bfseries\boldmath $-29$ [$-41, -14$]} & $+1.9$ [$-0.6, +4.6$] \\
MP-TSP, $\sigma=0.6$ & (reference) & {\bfseries\boldmath $-38$ [$-53, -19$]} & {\bfseries\boldmath $-51$ [$-61, -40$]} & $+1.3$ [$-1.1, +4.0$] \\
\bottomrule\end{tabular}

\end{table}

\textbf{Other observations, rewards and green limits.} The released view is one choice. The builder code computes the movement and phase features from the decision and vehicle tables and can be changed to produce other features. The comparison of rebuilt and live features (Section~\ref{sec:roundtrip}) is included as a test for such changes. Rewards other than ours can be computed from the raw objectives, the vehicle table or the crossing table. A view under other green limits may contain only episodes whose logged actions are all feasible under these limits (Table~\ref{tab:envelopes}). Relabelling a logged action to make an episode fit would change the data.

\section{Limitations}\label{sec:limitations}
\textbf{Simulation and demand.} The records come from simulation with synthetic demand derived from AADT values and conditioned on signal capacity, synthetic bus timetables without stops or dwell times, no pedestrians, one controlled signal per scenario and fixed-time neighbours whose offsets were not recorded. The simulation of all IZ intersections uses fixed-time control and one to three demand seeds. The fixed-time programs of the neighbours and the reward normalization are part of the scenario definition. Changing them defines a different dataset.

\textbf{Selection.} The 100 intersections were selected and screened for served demand, many phases and room for adaptive control (Section~\ref{sec:trajectories}), so results describe this set and not IZ as a whole. The released selection records allow drawing other sets.

\textbf{Coverage.} Logged data cannot show what an action that no controller took would have caused. The 29 logged controller configurations bound the behaviour the data cover, and some of them coincide at some intersections (Section~\ref{sec:coverage}). The vehicle table covers the 250\,m region on incoming lanes only, so downstream queues cannot be reconstructed from it.

\section{Conclusion}\label{sec:conclusion}
\dsname{} provides \dsEpisodes{} simulated episodes for studying traffic signal control with bus priority. It comes with corrections to the demand generator of IntersectionZoo~\cite{jayawardana2025intersectionzoo}, at least one of which applies at \dzAnyErrAll\,\% of its intersections (Fig.~\ref{fig:audit}a), and with an optional capacity conditioning that reduces the demand at overloaded intersections (Section~\ref{sec:scenarios}). The contributions concern the dataset and the IntersectionZoo framework.

\textbf{Dataset.} The open datasets for signal control that we found store one aggregated observation and one scalar reward per decision. \dsname{} stores the state of every vehicle near the signal, the crossing record of every vehicle and the feasible actions of every decision, so that researchers can define and test their own observations and rewards without rerunning the simulation. It holds about two orders of magnitude more decisions than the largest of those datasets, and to our knowledge it is the first whose controllers trade off two objectives, bus delay and car delay. The 100 intersections have two to six signal phases and lie in all ten cities. The release defines five folds of intersections, balanced by phase group, to test transfer to controlled intersections that were not in the training data, and a separate grouping that holds out two cities at a time to test transfer to unseen cities.

\textbf{IntersectionZoo.} IZ offers far more realistic intersections than earlier benchmarks (\dsIZsites{}), but our audit found four errors in its demand generator, among them a turning rule that can send most of the traffic of an approach into a right turn. In addition, the generator schedules more traffic than many signals can serve: the median intersection loses \dzNeverMedRAll\,\% of its scheduled vehicles, and \dzGtTenRAll\,\% of the intersections lose more than a tenth. At such intersections a controller can improve a delay-based score by keeping vehicles out of the network. We correct all four. The optional capacity conditioning reduces the demand to what the controlled signal can serve and re-times its fixed-time program for the reduced demand. The median loss is \dzNeverMedCAll\,\% with the corrected generator, \dzNeverMedDAll\,\% with conditioned demand and \dzNeverMedTAll\,\% with the re-timed program. The conditioning models the controlled signal only and leaves the neighbouring programs unchanged, so \dzGtTenTAll\,\% of the intersections still lose more than a tenth of their scheduled vehicles. We therefore release the simulated loss of every intersection, so that users can screen intersections for their application. These changes made the logged episodes possible and open IZ to online learning and evaluation at many intersections, from signal control to eco-driving and green-light speed advisory.

\section*{Data availability}
All records described here are available at \datarepo~\cite{adam2026datarepo} under the \datalicence{} licence, except for bundled components that keep their own licences. The DOI refers to version 1.0.0 only. The deposit contains a manifest of its archives with their sizes and SHA-256 checksums (\texttt{FILELIST.tsv}), the checksum of every single file (\texttt{CHECKSUMS.sha256}), and the files \texttt{LICENSE} and \texttt{NOTICE} with the licence of every component. The generated SUMO networks of the 100 intersections are part of the deposit and keep the MIT licence of IntersectionZoo. The networks and count files of all other IntersectionZoo intersections are not part of it. They must be obtained from the IntersectionZoo project (commit 912d102) under its own licence~\cite{jayawardana2025intersectionzoo}.

\section*{Code availability}
Two repositories hold the code, both under the \codelicence{} licence.

\textbf{Dataset repository.} \coderepo{} (commit \texttt{49419f4}) contains the IntersectionZoo code with the corrected demand generator and the Python package that loads the dataset, computes the derived quantities and the logged reward, builds the learning view, regenerates the network and route files of any intersection and route, evaluates the released policies and verifies the files. Its example \texttt{examples/quickstart.py} loads one episode, joins the three tables, rebuilds the observation of the logged policy, reproduces its actions with the released policy and builds the learning view with its reward and both masks.

\textbf{Simulation environment.} \url{https://github.com/urbanAIthi/morl-tsp} (commit \texttt{0f4001f}) contains the simulation environment with the controllers and the logger. The episodes were collected with an internal version of this environment and SUMO~1.25.0 (column \texttt{source\_revision} of the episode table, two revisions, see \emph{Notes} in Section~\ref{sec:structure}). The public version is a cleaned copy of the same code. Run from clean copies of both repositories, it simulated 125 episodes at 25 intersections, covering all 17 controller arms and the five bus weights, identically to the release in every column within its resolutions.

\bibliographystyle{IEEEtranN}
\bibliography{main}

\section*{Use of large language models}
The design of the dataset, the experiments and all decisions on the structure, framing and content of this paper are the authors' own. No data were generated by a language model: all records come from SUMO simulations. The authors used Anthropic's Claude models and, to a lesser extent, OpenAI's GPT models as assistants: for parts of the code written after the core simulation environment, for the scripts that produce the figures and tables from the released records, for the literature search and the compilation of the bibliography, and for drafting and proofreading the text under the authors' direction and revision. The authors checked the reported values and the cited sources and take full responsibility for the content.

\section*{Author contributions}
P.-R.A. conceived the resource, developed the software, ran the simulations and the validation and wrote the manuscript. A.H. and M.G. supported the development of the code and reviewed the manuscript. S.S. supervised the work and reviewed the manuscript. All authors approved the final version.

\section*{Competing interests}
The authors declare no competing interests.

\end{document}